%% file: main-arxiv.tex
\documentclass{article}
\usepackage{iclr2027_conference,times}

\usepackage{hyperref}
\usepackage{url}
\usepackage{latexml}
\hypersetup{pdftitle={Graph Neural Diffusion as the Prior for In-Context Node Classification},
            pdfauthor={Jeongwhan Choi, Woosung Kang, Sehun Lim, Noseong Park}}

\usepackage{amsmath,amssymb}
\usepackage{booktabs}
\usepackage{graphicx}
\usepackage{xcolor}
\usepackage{colortbl}
\usepackage{enumitem}
\usepackage{subcaption}
\usepackage{float}
\usepackage{wrapfig}
\usepackage{needspace}

\newcommand{\Ahat}{\hat{A}}
\newcommand{\ours}{\textsc{GadrPFN}}

\newcommand{\stp}[1]{\textcircled{\raisebox{-0.2pt}{\scriptsize #1}}}

\title{Graph Neural Diffusion as the Prior for\\In-Context Node Classification}

\iflatexml
\author{Jeongwhan~Choi\textsuperscript{1}\thanks{Part of this work was done while visiting Georgia Institute of Technology.}, Woosung~Kang\textsuperscript{2}, Sehun~Lim\textsuperscript{2}, Noseong~Park\textsuperscript{2}\thanks{Corresponding author.}\\
\textsuperscript{1}Information \& Electronics Research Institute, KAIST\\
\textsuperscript{2}School of Computing, KAIST}
\else
\author{Jeongwhan~Choi\textsuperscript{1}\thanks{Part of this work was done while visiting Georgia Institute of Technology.}\phantom{$^{*}$}, Woosung~Kang\textsuperscript{2}, Sehun~Lim\textsuperscript{2}, Noseong~Park\textsuperscript{2}\thanks{Corresponding author.}\\
{\normalfont\small \textsuperscript{1}Information \& Electronics Research Institute, KAIST \quad \textsuperscript{2}School of Computing, KAIST} \\
{\normalfont\small \texttt{\{jeongwhan.choi, noseong\}@kaist.ac.kr}}
}
\fi

\iclrfinalcopy

\begin{document}
\addtocontents{toc}{\protect\setcounter{tocdepth}{-1}}

\maketitle

\begin{abstract}
Prior-fitted networks (PFNs) are pretrained on synthetic tasks sampled from a prior and make predictions on a new dataset in a single forward pass. Recently, PFN-based node classifiers have emerged as competitive models that classify the nodes of a new graph without training on it. For such models, the prior determines how the graph structure shapes the node features, and thus what the network can learn about graphs. However, the priors of existing PFN-based node classifiers either generate the features independently of the graph or only aggregate them over neighbours, and therefore produce a narrow range of the relations between features and graph structure found in real graphs. Graph neural diffusion views message passing as the integration of a diffusion equation on the graph, and subsequent work has proposed a variety of propagation schemes by adding terms such as reaction and advection. In this work, we propose \ours{}, a PFN for node classification whose prior generates each task through graph neural diffusion. In each task, a node state on a random graph evolves under an advection--diffusion--reaction equation for a randomly drawn time, so that diffusion smooths the state along the edges and reaction sharpens it against them, and the node features are read from this state. \ours{} is trained from scratch on about half a million synthetic tasks in about five hours on a single GPU, whereas the strongest in-context node classifiers build on tabular foundation models pretrained on far more data. On 28 benchmarks, \ours{} achieves the best mean accuracy and average rank on both homophilous and heterophilous graphs.
\end{abstract}

\section{Introduction}
\label{sec:intro}
Prior-fitted networks (PFNs) are pretrained on synthetic tasks sampled from a prior and make predictions on a new dataset in a single forward pass \citep{muller2022pfn,muller2025position}. They classify and regress small tables \citep{hollmann2023tabpfn,hollmann2025tabpfn,qu2025tabicl}, forecast and classify time series \citep{dooley2023forecastpfn,xie2026cauker}, recommend items \citep{kang2026srpfn}, and guide Bayesian optimisation \citep{muller2023pfns4bo}. Since pretraining uses no real data, the prior determines how a PFN behaves on a new dataset, and new capabilities have often come from new priors. For example, TabPFN handles temporal drift once its prior drifts \citep{helli2024drift}, and tabular and time-series foundation models improve when only their prior changes \citep{zhang2025mitra,xie2026cauker}.

\begin{figure}[t]
\centering
\begin{subfigure}[b]{0.46\textwidth}\centering\includegraphics[width=\textwidth]{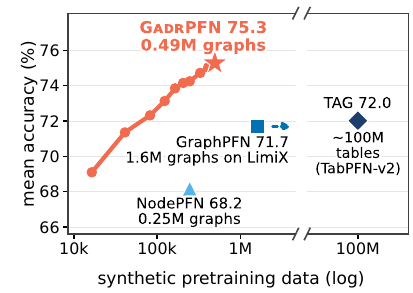}\caption{Accuracy against pretraining data.}\label{fig:teaser-data}\end{subfigure}\hspace{0.03\textwidth}
\begin{subfigure}[b]{0.46\textwidth}\centering\includegraphics[width=\textwidth]{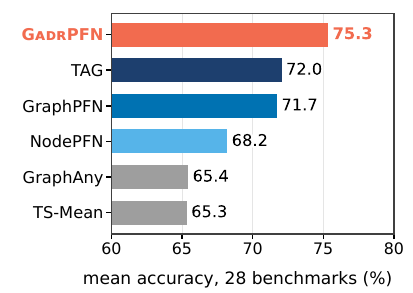}\caption{Accuracy on the 28 benchmarks.}\label{fig:teaser-bars}\end{subfigure}
\caption{\textbf{\ours{} trained from scratch against models built on pretrained tabular foundation models.} (a) Mean accuracy over the 28 benchmarks of Table~\ref{tab:main} against the synthetic data seen in pretraining, with graphs left of the axis break and tables right of it. The arrow marks the LimiX checkpoint that GraphPFN continues from \citep{eremeev2026graphpfn,zhang2025limix}, and TAG runs TabPFN-v2 with no graph pretraining \citep{hayler2025tag,hollmann2025tabpfn}. (b) The same means for the baselines of Table~\ref{tab:main}, with the best of the four GraphAny models.}
\label{fig:teaser}
\end{figure}
Recently, PFNs have been extended to classify the nodes of a new graph without training on it \citep{choi2026nodepfn,choi2027looped,eremeev2026graphpfn}, as other in-context node classifiers do \citep{zhao2025graphany,finkelshtein2025equivariance,hayler2025tag}. The strongest of these build on tabular foundation models \citep{hollmann2025tabpfn,zhang2025limix} and so rely on far more pretraining data than a graph PFN trained from scratch, which learns about graphs only from its prior (Figure~\ref{fig:teaser-data}).

For node classification, the prior must specify how the graph shapes the node features and labels. Graph neural diffusion views message passing in graph neural networks as the integration of a diffusion equation on the graph \citep{chamberlain2021grand}. The diffusion time determines how far a node's state moves, and the terms of the equation determine whether it moves towards or away from its neighbours \citep{han2024neuraldiffusion,choi2023gread,wang2023acmp}. This raises the question of how far, and in which direction, the prior of a graph PFN should let the graph act on node features.

\paragraph{Existing priors limit how the graph acts on the features.} NodePFN \citep{choi2026nodepfn} generates the features independently of the graph and then samples the graph from the labels, so the edges do not affect its features. GraphPFN \citep{eremeev2026graphpfn} lets a random share of the channels in each layer of its causal model aggregate over the neighbours. Apart from GraphPFN's degree and PageRank inputs, the graph acts in both priors only by aggregating neighbouring features into a node or not at all. Real graphs show a wider range of relations between features and structure \citep{zhu2020beyond,platonov2023characterizing}, and half of the 28 benchmarks lie outside the range generated by either prior (Figure~\ref{fig:plane}a). A PFN learns the relations generated by its prior, and on the heterophilous benchmarks our prior alone increases the accuracy of the same network (Table~\ref{tab:prior-q1}).

\paragraph{Graph neural diffusion as the prior.} So far, graph neural diffusion has been used to design network architectures. We instead use it to design the prior of our graph PFN, which we call \ours{}\footnote{Pronounced \emph{gadder} (\textbf{G}raph \textbf{A}dvection--\textbf{D}iffusion--\textbf{R}eaction). Code: \href{https://github.com/jeongwhanchoi/GadrPFN}{github.com/jeongwhanchoi/GadrPFN}}, in the same way that drift was built into the prior of TabPFN \citep{helli2024drift}. In our prior, a hidden node state evolves on the sampled graph under the advection--diffusion--reaction equation of graph neural diffusion \citep{chamberlain2021grand,choi2023gread,eliasof2024adrgnn}. Each task draws the terms of the equation and the time of the flow. Diffusion smooths the state along the edges, and reaction sharpens it against them. The labels can additionally be smoothed or sharpened for a \emph{separate label time} (\S\ref{sec:prior}). We call this a graph neural diffusion prior. NodePFN's prior is the special case in which the state does not depend on the graph and the graph is generated from the labels, and GraphPFN's GCN aggregation is one explicit Euler step of diffusion (\S\ref{sec:design}). This allows us to compare priors with the graphs and the labels held fixed. The network integrates the same equation on the observed graph with learned coefficients (\S\ref{sec:network}).

\paragraph{Our prior increases accuracy.} On 28 benchmarks under the protocol of GraphAny \citep{zhao2025graphany}, \ours{} reaches $75.3$ mean accuracy against $72.0$ for the strongest baseline (Figure~\ref{fig:teaser-bars}). It is trained from scratch in about five hours on one GPU with a fraction of the pretraining data behind TAG and GraphPFN, and its accuracy is still increasing at the end of pretraining (Figure~\ref{fig:teaser-data}). It achieves the best average rank on both homophilous and heterophilous graphs, and its gain over NodePFN is larger on heterophilous graphs (\S\ref{sec:main}). With the network, the recipe and the budget fixed, replacing NodePFN's prior with ours increases the mean accuracy on both networks (\S\ref{sec:ablation}). On our prior, the network relies more on its graph layer and remains more non-linear throughout pretraining, whereas on NodePFN's prior it becomes closer to linear once its accuracy stops increasing (\S\ref{sec:learn}).

\textbf{Contributions.} (i)~A space of priors for node classification in which the time and the direction of the graph's action on the features and on the labels are drawn per task, and a network that integrates the same equation (\S\ref{sec:method}). (ii)~A comparison on 28 benchmarks and three further protocols (\S\ref{sec:main}), in which \ours{} outperforms models built on tabular foundation models with far less pretraining data (Figure~\ref{fig:teaser-data}). (iii)~Controlled comparisons that change only the prior (\S\ref{sec:ablation}), which our sampler allows because it contains NodePFN's prior and can use GraphPFN's aggregation (Appendix~\ref{app:relation}). (iv)~An analysis of what a graph prior generates (\S\ref{sec:coverage}) and what the network learns from it (\S\ref{sec:learn}).

\section{Background and related work}
\label{sec:background}
\paragraph{Problem setting and PFNs.} A task is a graph $G=(\mathcal{V},\mathcal{E})$ with $N$ nodes, normalised adjacency $\Ahat$ with self loops and Laplacian $L=I-\Ahat$, a feature matrix $X\in\mathbb{R}^{N\times F}$, labels $y$ over $c$ classes, and a context set $\mathcal{C}\subset\mathcal{V}$ of labelled nodes. The network receives $(G, X, y_{\mathcal{C}})$ and returns a class distribution for every node outside $\mathcal{C}$ in one forward pass. A PFN is pretrained on tasks $\xi=(G,X,y)$ drawn from a synthetic prior $p(\xi)$ by minimising
\begin{equation*}
\mathcal{L}(\theta)=\mathbb{E}_{\xi\sim p(\xi)}\,\mathbb{E}_{\mathcal{C}}\Big[-\textstyle\sum_{v\notin\mathcal{C}}\log q_\theta\big(y_v\mid G,X,y_{\mathcal{C}}\big)\Big],
\end{equation*}
over context sets of random size and membership. The minimiser of $\mathcal{L}$ over all distributions $q$ is the posterior predictive distribution under $p(\xi)$, so in-context prediction on a real task approximates Bayesian inference under the prior \citep{muller2022pfn}.
\paragraph{Priors of PFNs.} TabPFN \citep{hollmann2023tabpfn,hollmann2025tabpfn} and TabICL \citep{qu2025tabicl} generate a table by propagating random causes through a random structural causal model (SCM), and Mitra extends this prior with tree-based generators \citep{zhang2025mitra}. Priors for time series generate dynamical processes, from Gaussian-process kernels composed with an SCM \citep{xie2026cauker} to chaotic systems \citep{lai2026panda}. Recent work compares the tasks of a prior with real data through dataset statistics and relates it to accuracy \citep{turkmen2026priors,zhao2026coverage}.
\paragraph{PFNs for node classification.} NodePFN \citep{choi2026nodepfn} and GraphPFN \citep{eremeev2026graphpfn} pretrain a network for node classification on synthetic graphs drawn from a prior. NodePFN is trained from scratch and processes a task with context--query attention and a GCN layer. GraphPFN adds attention-based neighbourhood aggregation to the tabular foundation model LimiX \citep{zhang2025limix} and takes the raw feature matrix as input. TAG \citep{hayler2025tag} and TabPFN-GN \citep{choi2025tabpfngn} instead convert the graph into a table for TabPFN without graph pretraining. \S\ref{sec:design} relates the priors of NodePFN and GraphPFN to our sampler.
\paragraph{Towards graph foundation models.} Other work also aims to build a single model for many graphs. GraphAny \citep{zhao2025graphany} and TS-GNNs \citep{finkelshtein2025equivariance} classify a new graph without training on it, by weighting closed-form predictors and through label-permutation-equivariant statistics, respectively. Graph foundation models pretrain on collections of real graphs and adapt to a new one from its labelled nodes or by fine-tuning on it, some with a language model \citep{ma2026gilt,eliasof2026allin,lee2026viewspace,liu2024ofa,xia2026anygraph,gutteridge2026goblin}. Appendix~\ref{app:full} describes these models and why Table~\ref{tab:main} excludes them.
\paragraph{Graph neural diffusion.} GRAND \citep{chamberlain2021grand} interprets message passing as integrating a diffusion equation on the graph. One explicit Euler step of $\partial_t X=-LX$ of size $\tau$ gives $(1-\tau)X+\tau\Ahat X$, which for $\tau=1$ is GCN averaging. Later models extend the equation with a source term \citep{thorpe2022grandpp} and to climate \citep{hwang2021nde,choi2023nade}, air quality \citep{hettige2024airphynet} and recommendation \citep{choi2021ltocf,choi2023bspm,choi2023rdgcl}. Reaction counters oversmoothing on heterophilous graphs \citep{choi2023gread}, and advection transports features along the edges \citep{eliasof2024adrgnn,wu2025advdifformer}. Repulsive forces sharpen a node against its neighbours \citep{wang2023acmp,digiovanni2023energies}, and a second-order term makes the flow oscillate \citep{rusch2022graphcon}. \citet{han2024neuraldiffusion} survey these models. We take the equation and its terms from them, draw their coefficients per task in the prior (\S\ref{sec:prior}) and learn them in the network (\S\ref{sec:network}).
\paragraph{Two statistics of a graph.} We characterise real and synthetic graphs by the extent to which their labels and features follow the edges. For the labels we use the adjusted homophily $h_{\mathrm{adj}}$ of \mbox{\citet{platonov2023characterizing}}, which is close to $0$ for random labels regardless of the number and the sizes of the classes, and negative when neighbours share a label less often than random labels would. For the features we use a Dirichlet-energy form of feature smoothness \citep{hou2020measuring}, which is close to $0$ for features drawn without the graph (Appendix~\ref{app:plane}). Studies of heterophily usually vary how far the labels follow the edges \citep{zhu2020beyond,platonov2023critical}, often using contextual stochastic block models that generate the graph and the features from the labels \citep{deshpande2018contextual,chien2021gprgnn}. In such graphs the features follow the edges only through the labels.

\section{\ours{}}
\label{sec:method}
\begin{figure}[t]
\centering
\begin{subfigure}[t]{3.74in}\centering\includegraphics[width=\textwidth]{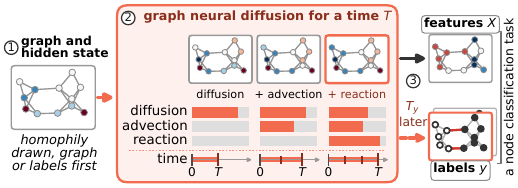}\caption{One task of the prior.}\label{fig:method-a}\end{subfigure}\hfill
\begin{subfigure}[t]{1.66in}\centering\includegraphics[width=\textwidth]{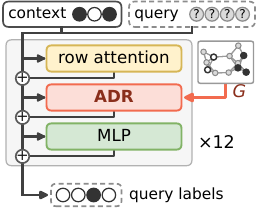}\caption{Network architecture.}\label{fig:method-b}\end{subfigure}
\caption{\textbf{Graph neural diffusion in the prior and in the network.} (a) A hidden node state from a random causal model flows on a random graph under equation~(\ref{eq:adr}) for a time $T$, and the features and a target are read before or after it. Three examples show the drawn terms and time with a tick per integration step, and the labels of the coral one are smoothed or sharpened for a separate label time $T_y$. (b)~Twelve blocks of row attention, ADR on $G$ with learned coefficients, and an MLP.}
\label{fig:method}
\end{figure}

A \ours{} task is generated in three steps (Figure~\ref{fig:method-a}). Step \stp{1} samples a graph and a hidden node state on it, \stp{2} evolves the state under graph neural diffusion for a sampled time $T$, and \stp{3} reads the features and labels from it. We call such a prior a graph neural diffusion prior, since the graph acts on the state through graph neural diffusion, which our network also integrates (\S\ref{sec:network}).

\paragraph{Design goals.}\label{sec:motivation} We design the prior to reflect properties of real graphs and to support controlled comparisons. On the 28 benchmarks the labels and the features follow the edges to different degrees. On Air-USA and BlogCatalog the labels follow the edges, with $h_{\mathrm{adj}}$ near $0.27$, while the feature smoothness stays below $0.02$, and on $6$ of the 28, neighbours share a label less often than random labels would (Appendix~\ref{app:plane}). The prior therefore draws its graphs from the same communities and causes as the features and averages the state along them, so the smoothness of the features varies widely across tasks (\stp{1}, Figure~\ref{fig:plane}a). Its block model controls how far the labels follow the edges, below or above the level of random labels (\stp{1}). The flow lets the graph act on the state for a drawn time, smoothing it by diffusion and sharpening it by reaction (\stp{2}). The separate label time moves the labels further along the edges than the features, or against them (\stp{3}). The sampler also contains NodePFN's prior and GraphPFN's GCN aggregation as special cases, so that priors can be compared with everything else fixed (\S\ref{sec:design}).

\subsection{Graph neural diffusion prior}
\label{sec:prior}
Figure~\ref{fig:method-a} illustrates one task of the prior, with $N\in[256,1024]$ nodes and up to $98$ features.

\paragraph{\stp{1} Graph and state.} The sampler draws community memberships for the nodes and then the edges. Most graphs come from a block model whose edges favour a node's own community, other communities or one partner community, and the rest come from other random graph generators (Appendix~\ref{app:arch}). The edge homophily is drawn per task from $[0.02,0.98]$, below or above the level of random labels. In $40\%$ of the tasks the sampler follows NodePFN's order instead, drawing the features and the label first and the graph from the labels. As in TabPFN and NodePFN, a random causal model maps random causes through random non-linear layers $Z^{(\ell+1)}=W_\ell\,\sigma(Z^{(\ell)})+\text{noise}$, with one cause vector per node shifted by its community. We call the $N\times d_z$ matrix of one layer, with $d_z$ hidden units per node, the hidden node state $Z$. Between its layers the model may average the state along the graph, and the features and the labels are columns of these layers (\stp{3}), so the graph affects both through the state.

\paragraph{\stp{2} Graph neural diffusion for a time $T$.} At one to three random layers of graph-first tasks, $Z$ is replaced by its state after flowing on the sampled graph for a time $T$,
\begin{align}
\frac{dZ}{dt} &= F(Z) = \underbrace{-\alpha\,L Z}_{\text{diffusion}} \;+\; \underbrace{\kappa\,V Z}_{\text{advection}} \;+\; \underbrace{\beta\, r(Z)}_{\text{reaction}} \;+\; \underbrace{\gamma\,(Z_0 - Z)}_{\text{restart}},\qquad Z(0)=Z_0, \label{eq:adr}\\
Z_{k+1} &= Z_k + \tfrac{T}{K}\,F(Z_k),\qquad k=0,\dots,K-1, \label{eq:prior-euler}
\end{align}
where $L$ is the Laplacian of \S\ref{sec:background} and $Z_0$ the state where the flow is inserted. Diffusion averages a node with its neighbours \citep{chamberlain2021grand}. The reaction $r$ is one of the GREAD terms \citep{choi2023gread}. Its band-pass form sharpens the state against the neighbours, and its Allen--Cahn and Zeldovich forms push each node towards stable values, which keeps communities apart. Advection transports the state along a velocity field $V$ \citep{eliasof2024adrgnn,wu2025advdifformer}, drawn at random for each edge and antisymmetric in direction (Appendix~\ref{app:spec}). Restart pulls the state back towards $Z_0$ \citep{gasteiger2019appnp}. The coefficients are drawn per task from mixtures with mass at zero, so most tasks use one or two terms, which are unknown to the network, and some add a second-order term. The terms determine whether the state moves towards or away from its neighbours, and the time determines how far it moves. The time is drawn as $T\sim U(0,T_{\max})$ with $T_{\max}=1$ and shared evenly by the layers, and $K$ is two at the median and at most twelve (Appendix~\ref{app:arch}).

\paragraph{\stp{3} Observation.} The state itself is never observed. As in TabPFN, the features $X$ and a scalar target are read from the causal model, from its causes, its output or random hidden nodes, so a feature can be read before or after the flow. In half of the graph-first tasks the labels are the community memberships, as in a block model. Otherwise the target is cut into classes at random values or quantiles, and in the graph-first order it is first smoothed or sharpened on the graph for a further time $T_y\sim U(0,T_{\max})$, or left unchanged (Appendix~\ref{app:arch}). Smoothing makes neighbours share a class more often than the features suggest, and sharpening places them in different classes. We call $T_y$ the \emph{separate label time}. The labels thus reflect another point of the flow than the features.

\subsection{Network architecture}
\label{sec:network}
The network is a stack of $12$ blocks of width $d=512$ over one row per node (Figure~\ref{fig:method-b}). A node's row starts as a linear embedding of its feature vector, plus an embedding of its label if the node is in the context (Appendix~\ref{app:arch}). Each block applies three residual branches in turn, each behind a normalisation layer $\mathrm{N}$,
\begin{equation}
h \leftarrow h + \mathrm{Attn}(\mathrm{N}(h)),\qquad
h \leftarrow h + \mathrm{ADR}(\mathrm{N}(h);\,G),\qquad
h \leftarrow h + \mathrm{MLP}(\mathrm{N}(h)),
\label{eq:block}
\end{equation}
and only the middle branch uses the edges. The first branch is self-attention among the rows of the task with the in-context mask, context rows and query rows alike attending to the context rows only. Through it, a query node is compared with the labelled nodes. The last branch is the feed-forward network of a Transformer block, which transforms each row independently. The row embedding follows NodePFN, and Appendix~\ref{app:arch} details the attention, the heads and the ADR layer.

\paragraph{ADR layer.} So that the graph module has the terms of the prior's equation, $\mathrm{ADR}$ integrates equation~(\ref{eq:adr}) on the observed graph with coefficients learned per channel instead of drawn. The input row is mapped to $h_0=W_{\mathrm{in}}x$ and takes $K=2$ steps of equation~(\ref{eq:prior-euler}) over unit time, with a learned momentum between them, on
\begin{equation}
F_\theta(h) = \underbrace{-\alpha\,(I-A_{\mathrm{att}})\,h}_{\text{diffusion}} \;+\; \underbrace{\kappa\,Vh}_{\text{advection}} \;+\; \underbrace{b_{\mathrm{ac}}\,(h-h^3) + b_{\mathrm{bs}}\,(\Ahat-\Ahat^2)\,h}_{\text{reaction}} \;+\; \underbrace{\gamma\,(h_0-h)}_{\text{restart}}, \label{eq:rhs}
\end{equation}
and returns $W_{\mathrm{out}}(h_K-h_0)$, which is the change the flow makes to the row. Equation~(\ref{eq:rhs}) has the terms of $F$ in equation~(\ref{eq:adr}), with learned coefficients $\theta$ (Table~\ref{tab:terms} in Appendix~\ref{app:arch}). The layer learns two operators that the prior keeps fixed. The diffusivity $A_{\mathrm{att}}$ replaces $\Ahat$ with an edge softmax that lets the layer choose which neighbours to average, as in GRAND, and the velocity field $V$ comes from a learned potential. The coefficients and the momentum are per-channel parameters (Appendix~\ref{app:arch}). Since $A_{\mathrm{att}}$ is initialised close to the mean over the neighbours, the layer starts close to the diffusion of the prior. \S\ref{sec:ablation} compares other graph modules.

\subsection{Relation to the existing priors}
\label{sec:design}
This section relates the priors of NodePFN and GraphPFN to our sampler, which allows \S\ref{sec:ablation} to exchange priors with everything else fixed. With the flow and the averaging of \stp{1} off, and the other switches of Appendix~\ref{app:relation}, the state does not depend on the graph and the sampler draws NodePFN's tasks. GraphPFN's GCN aggregation is one Euler step of diffusion alone with $\alpha T=1$ on the normalised adjacency without self loops. Equation~(\ref{eq:prior-euler}) takes such a step as $Z_T=(1-\lambda)Z_0+\lambda\Ahat Z_0$ with $\lambda=\alpha T$, which is the averaging layer of \stp{1} and differs from GraphPFN's step only by the self loops of $\Ahat$. We verify both identities in the code, and Table~\ref{tab:criteria} lists the switches (Appendix~\ref{app:relation}).

In addition, the sampler includes terms that neither prior has. As in GREAD, the reaction sharpens the state or keeps communities apart, advection transports the state, and restart retains part of the initial state. The labels can also be smoothed or sharpened for a separate label time.
\subsection{Pretraining and inference}
\label{sec:training}
Every pretraining step draws eight tasks of up to $1{,}024$ nodes from the prior and minimises the loss of \S\ref{sec:background} on context sets of random size. The final model trains for $60$ epochs of $1{,}024$ steps in about five hours on one GPU (Appendix~\ref{app:training}). At inference all labelled nodes form the context of one forward pass. As in NodePFN, the features are reduced in dimension and smoothed along the graph, and an ensemble over feature permutations is averaged, with these settings chosen per dataset (Appendix~\ref{app:hparams}). Feature columns beyond the input width of the network are subsampled, and classes beyond its class count are read through random class partitions (Appendix~\ref{app:setup}).

\section{Experiments}
\label{sec:results}
\S\ref{sec:main} compares \ours{} with the in-context node classifiers on 28 benchmarks and with recent models on the graphs they report, and then with fewer labels, on text-attributed graphs and on a large graph, to test whether its lead holds outside that protocol. \S\ref{sec:ablation} changes the prior with the network fixed, and the network with the prior fixed, to test whether the prior accounts for the lead. \S\ref{sec:coverage} and \S\ref{sec:learn} then examine how the prior changes the generated graphs and the network pretrained on it.

\subsection{Setup}
\label{sec:setup}
\begin{table}[t]
\centering\scriptsize
\setlength{\tabcolsep}{1.6pt}
\caption{Test accuracy on the 28 benchmarks. Bold marks the best per row and underline the runner-up, and the marks give the source or preprocessing of a cell (Appendix~\ref{app:setup}).}
\label{tab:main}
\input{tables/main_arxiv}
\end{table}
\paragraph{Benchmarks and baselines.} We use 28 benchmarks under the protocol of GraphAny \citep{zhao2025graphany}. They are the 23 graphs of NodePFN's Table~1 \citep{choi2026nodepfn} and five more GraphAny graphs, split into NodePFN's homophilous and heterophilous blocks of 17 and 11 (Appendix~\ref{app:setup}). Graphs without public splits have $20c$ labelled nodes, and accuracy is the mean over five runs. The baselines are the in-context node classifiers of \S\ref{sec:background}, namely the four GraphAny models, TS-Mean, TAG, NodePFN and GraphPFN, and Appendix~\ref{app:full} adds supervised ones.
\paragraph{Budgets and settings.} Our models share the recipe of \S\ref{sec:training}, and every prior comparison is made at equal budget. \ours{} is evaluated with per-dataset inference hyperparameters (Appendix~\ref{app:hparams}), and Appendix~\ref{app:relation} gives the settings of the controlled comparisons.

\subsection{How well does \ours{} classify nodes?}
\label{sec:main}
\paragraph{Main comparison.} In Table~\ref{tab:main}, \ours{} has the best mean accuracy, $75.3$ against $72.0$ for TAG and $71.7$ for GraphPFN, and the best average rank on the homophilous graphs, on the heterophilous graphs and on all 28. It outperforms NodePFN on every graph, by a larger margin on the heterophilous block, and its difference from every baseline is significant under a paired Wilcoxon test with Holm correction (Appendix~\ref{app:stats}). Without the per-dataset selection of \ours{}, and with the settings of Table~\ref{tab:main} frozen on further splits that no selection used, \ours{} has the best mean accuracy and average rank of the three PFNs (Appendix~\ref{app:no-selection}).
\paragraph{Recent models.} RGVT \citep{lee2026viewspace} and Sigil-nc \citep{yomtov2026sigil} fit a predictor on each target graph's labels and report 27 and 23 of the graphs, on which \ours{} averages $74.9$ against $71.6$ for RGVT and $77.7$ against $68.1$ for Sigil-nc (Table~\ref{tab:main-trained}). It also outperforms MeanGNN, TS-GAT and the Cora-trained GOBLIN \citep{gutteridge2026goblin} on every graph they report (Appendix~\ref{app:full}).

\begin{figure}[t]
\centering
\begin{subfigure}[b]{0.32\textwidth}\centering\includegraphics[width=\textwidth]{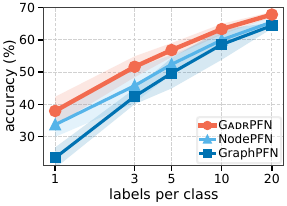}\caption{Six graphs with few labels.}\label{fig:kshot-mean}\end{subfigure}\hfill
\begin{subfigure}[b]{0.32\textwidth}\centering\includegraphics[width=\textwidth]{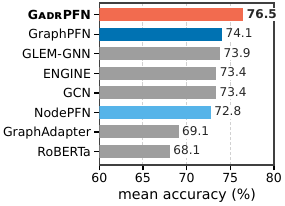}\caption{Six GLBench graphs.}\label{fig:glb-bar}\end{subfigure}\hfill
\begin{subfigure}[b]{0.32\textwidth}\centering\includegraphics[width=\textwidth]{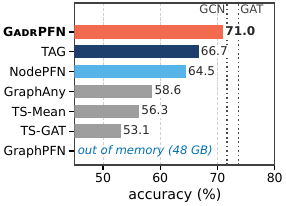}\caption{ogbn-arxiv with 169k nodes.}\label{fig:arxiv-bar}\end{subfigure}
\caption{\textbf{Beyond the protocol of Table~\ref{tab:main}.} (a) Bands are one standard deviation over five label draws. (b) Mean over six of the seven graphs, with grey methods trained on each graph's labels. (c)~None of the models shown as bars trains on ogbn-arxiv, unlike the dotted GCN and GAT.}
\label{fig:beyond}
\end{figure}
\paragraph{Fewer labels per class.}\label{sec:kshot} Under the ProG few-shot protocol \citep{zi2024prog} on six graphs, with $1$ to $20$ labelled nodes per class, \ours{} has the highest mean accuracy of the three PFNs at every budget, and its lead over GraphPFN grows as labels become scarcer, to $38.0$ against $23.4$ at one labelled node per class (Figure~\ref{fig:kshot-mean}, per graph in Appendix~\ref{app:prog}, all 28 graphs in Appendix~\ref{app:fewshot28}). From three labelled nodes per class it outperforms ProG's fine-tuned GNN on Cora and Citeseer and its prompt-tuning methods on Cora.
\paragraph{Text-attributed graphs.}\label{sec:glbench} On the seven graphs of GLBench \citep{li2024glbench}, \ours{} trains on none of the graphs and encodes each node's text with a frozen 110M-parameter encoder, far smaller than the 7B language model that six of the LLM-based methods run. It has the best mean accuracy and rank, $75.8$ against $74.2$ for GLEM-GNN, and the best accuracy on four of the seven graphs (Appendix~\ref{app:glbench}). NodePFN and GraphPFN use the same vectors and remain below it (Figure~\ref{fig:glb-bar}), so the encoder does not explain its lead over them, whereas its lead over the GNNs relies on it.
\paragraph{Large graphs.}\label{sec:large} Beyond the $1{,}024$ nodes of a pretraining task, accuracy falls on none of the eight benchmarks with more labelled nodes and rises by $9.6\%$ on Roman-Empire (Appendix~\ref{app:ctx}). On ogbn-arxiv, with $91$k labelled nodes as context, \ours{} reaches $71.0$ against $66.7$ for TAG and is the best of models that do not train on it (Figure~\ref{fig:arxiv-bar}). GCN, GAT, RGVT and Sigil-nc, trained on those labels, reach $70.3$ to $73.7$, and \ours{} is within that range without training (Appendix~\ref{app:arxiv}).

\subsection{Does the gain come from the prior or the network?}
\label{sec:ablation}

\begin{wraptable}[14]{r}{0.53\textwidth}
\vspace{-12pt}
\centering\footnotesize\setlength{\tabcolsep}{3.3pt}
\caption{\textbf{Three priors on two networks.} Mean accuracy over the 28 benchmarks. \ours{} w/ GraphPFN agg.\ is our prior with one GraphPFN aggregation per layer of its causal model in place of its averaging, flow and separate label time (Appendix~\ref{app:relation}).}
\label{tab:prior-q1}
\input{tables/prior_q1}
\vspace{-8pt}
\end{wraptable}
\paragraph{Changing only the prior increases accuracy.} With the network and the recipe fixed, replacing NodePFN's prior with ours increases the mean accuracy under every common inference setting, by $2.7$ and $4.4$ on our network and $2.2$ on NodePFN's (Appendix~\ref{app:prior-common}). Table~\ref{tab:prior-q1} evaluates our prior at the settings of Table~\ref{tab:main} and the existing priors at NodePFN's released settings. Under NodePFN's released settings, the gain comes from two steps. Our graphs and labels add $1.4$, and the diffusion coupling of the features to the graph adds $1.3$. Averaging alone or the flow alone gives most of the second gain (Appendix~\ref{app:prior-parts}).
\begin{wraptable}{r}{0.36\textwidth}
\vspace{-12pt}
\centering\footnotesize
\caption{\textbf{Our network with one part changed.} Mean accuracy over the 28 benchmarks on the \ours{} prior.}
\label{tab:ablation}
\input{tables/ablation}
\vspace{-8pt}
\end{wraptable}
\paragraph{The difference grows with pretraining.} On our network the difference between the two priors grows over pretraining, mostly on the heterophilous block (Appendix~\ref{app:scaling}), and reaches $4.4$ at the end under the settings of Table~\ref{tab:main}.

\paragraph{The network needs a graph module.} Without a graph module the accuracy of our network drops from $75.3$ to $71.6$ (Table~\ref{tab:ablation}), so smoothing the features at inference does not replace it. The ADR layer outperforms NodePFN's GCN layer ($74.6$) and alone contains the prior's terms (Table~\ref{tab:terms}).

\subsection{What does each prior generate?}
\label{sec:coverage}
\begin{wrapfigure}[13]{r}{0.47\textwidth}
\vspace{-12pt}
\centering
\begin{subfigure}[t]{0.25\textwidth}\centering\includegraphics[width=\textwidth]{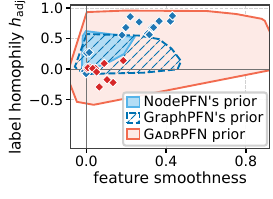}\caption{Region of each prior.}\end{subfigure}\hfill
\begin{subfigure}[t]{0.19\textwidth}\centering\includegraphics[width=\textwidth]{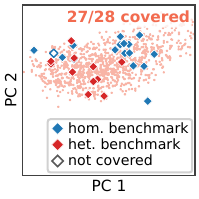}\caption{Coverage.}\end{subfigure}
\vspace{-6pt}
\caption{\textbf{What each prior generates.} (a) The region of $99\%$ of each prior's draws. (b) \ours{} draws and the benchmarks on two principal components of the six statistics.}
\label{fig:plane}\label{fig:cov}
\vspace{-10pt}
\end{wrapfigure}
Each prior is represented by $1{,}000$ synthetic tasks. GraphPFN's prior here is GraphPFN's own prior, sampled with the code and pretraining configuration that GraphPFN released. It differs from the row of Table~\ref{tab:prior-q1} that uses GraphPFN's aggregation in our prior. Besides the feature smoothness and the label homophily of Figure~\ref{fig:plane}a, Figure~\ref{fig:plane}b and Table~\ref{tab:proximity} use four more statistics of each graph. They are its mean degree, its number of classes, its class imbalance and how closely each feature follows its average over the neighbours (Appendix~\ref{app:plane}). Following \citet{xie2026cauker} and \citet{naeem2020reliable}, Table~\ref{tab:proximity} measures how close five sets of $200$ draws are to the benchmarks and how many they cover (Appendix~\ref{app:plane}).

\needspace{10\baselineskip}
\paragraph{Half the benchmarks lie outside both existing priors.} In Figure~\ref{fig:plane}a neither existing region reaches below an adjusted homophily of $-0.1$, and NodePFN's stays below a feature smoothness of $0.25$. In $1{,}000$ draws of either prior, at most one task in a hundred has features as smooth along the edges as the coauthorship graphs, and none has labels that run against the edges as on the WebKB graphs. The fourteen benchmarks outside both are Texas, Cornell and Wisconsin, whose labels run against the edges, and eleven of the twelve homophilous graphs with $h_{\mathrm{adj}}$ above $0.55$. The region of the \ours{} prior contains all 28, and in six statistics its draws cover $27$ (Figure~\ref{fig:plane}b).

\paragraph{The \ours{} prior comes closest on most measures.} In Table~\ref{tab:proximity} it has the smallest distribution gap in six statistics, $0.47$ against $0.79$ for GraphPFN's prior and $1.22$ for NodePFN's, and covers the most benchmarks in both spaces. Its draws lie nearest to the homophilous benchmarks in both spaces. On the heterophilous ones they are nearest in the two statistics and comparable to GraphPFN's prior in six, $0.95$ against $0.90$. These measures characterise the priors but do not by themselves explain Table~\ref{tab:prior-q1}, since similarity in task statistics only partly explains accuracy \citep{turkmen2026priors,zhao2026coverage}.

\needspace{6\baselineskip}
\subsection{What does the network learn from the prior?}
\label{sec:learn}
\begin{wrapfigure}[12]{r}{0.5\textwidth}
\vspace{-12pt}
\centering\captionsetup[subfigure]{skip=2pt}
\begin{subfigure}[t]{0.49\linewidth}\centering\includegraphics[width=\linewidth]{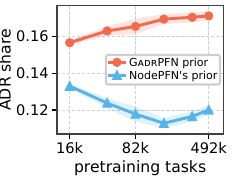}\caption{Use of the ADR layer.}\label{fig:learn-share}\end{subfigure}\hfill
\begin{subfigure}[t]{0.49\linewidth}\centering\includegraphics[width=\linewidth]{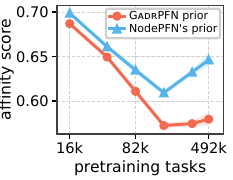}\caption{Non-linearity.}\label{fig:learn-nonlin}\end{subfigure}
\vspace{-6pt}
\caption{\textbf{What the network learns from the prior.} (a) Share of the residual update written by the ADR branch. (b) Affinity score of the activations. Bands show within-graph standard errors.}
\label{fig:learn}
\vspace{-8pt}
\end{wrapfigure}
\paragraph{The network relies more on its graph layer.} We track the networks on NodePFN's prior and on ours at six checkpoints on six probe graphs (Appendix~\ref{app:genmatrix}). The share of the residual update written by the ADR branch of equation~(\ref{eq:block}) grows from $0.157$ to $0.171$ on our prior and falls from $0.133$ to $0.120$ on NodePFN's prior (Figure~\ref{fig:learn-share}). It is higher on our prior on every graph and checkpoint and ends $1.4$ times as high, mostly at the expense of attention.
\paragraph{The network remains more non-linear.} How non-linear a pretrained network is reflects its expressive power and depends on its pretraining data, and more diverse synthetic data makes it more non-linear \citep{bouniot2025nonlinearity,xie2026cauker}. Our prior covers more of the benchmarks (\S\ref{sec:coverage}). The affinity score of \citet{bouniot2025nonlinearity} is $1$ for an affine activation and lower the more non-linear it is. After $163{,}840$ tasks the score of the network on NodePFN's prior rises from $0.61$ to $0.65$, so it computes closer to a linear map of its input, while its accuracy gains less than $1\%$. The network on our prior stays near $0.58$ while its accuracy rises (Figure~\ref{fig:learn-nonlin}). This is consistent with the more varied tasks of our prior.

\section{Concluding remarks}
\label{sec:conclusion}\label{sec:limitations}
We studied how the prior of a graph PFN shapes how the graph relates to node features. \ours{} generates each task with graph neural diffusion, in which a node state on a random graph evolves under an advection--diffusion--reaction equation for a random time. Trained from scratch on far less data than models built on tabular foundation models, it has the best mean accuracy and average rank on homophilous and heterophilous benchmarks. With the network, the recipe and the budget fixed, replacing NodePFN's prior with ours increases the mean accuracy of both networks, and on our prior the network relies more on its graph layer and remains more non-linear.
\paragraph{Limitations and scope.} Our scope is in-context node classification on graphs treated as undirected, without the fine-tuning that GraphPFN and TAG also support, and graphs with edge features, edge types or time stamps are outside the prior. Row attention is quadratic in the number of nodes.
\paragraph{Future work.} Accuracy is still rising at the end of our pretraining (Appendix~\ref{app:scaling}), so scaling the pretraining and the network is the next step. The prior could also be extended beyond node classification to node regression, link prediction and graph-level tasks, and to directed and dynamic graphs. The approach may also apply wherever a prior must specify how a structure shapes the data.

\section*{Acknowledgments}
This work was partly supported by the Institute for Information \& Communications Technology Planning \& Evaluation (IITP) grant funded by the Korean government (MSIT) (No. RS-2024-00457882, AI Research Hub Project). Jeongwhan Choi was also supported by the KAIST Jang Young Sil Fellow Program (Excellence Track).

\section*{AI use statement}
We used the large-language-model assistant Claude \citep{anthropic2026claude} and the machine translation service DeepL Translator \citep{deepl2026translator}, and the authors made the final decisions. Claude gave feedback on the analyses and on the interpretation of their results, and it helped write the code that plots the figures, summarise the related work that the authors had found and cited, and check the reported numbers against the result files. The authors interpreted the results and revised the figures. They conceived the idea of \ours{}, designed its prior, network and training method, generated the synthetic data, prepared and processed the datasets, chose the inference settings and ran the experiments. They also set the structure of the manuscript and its terminology, used Claude and DeepL to translate and refine the text, and then revised it.
\section*{Ethics statement}
\ours{} is pretrained only on synthetic graphs, so no real or personal data enters its weights. We evaluate it on public benchmarks used in prior work, whose sources and preprocessing are given in Appendices~\ref{app:setup} and~\ref{app:glbench}. Some of these benchmarks are networks of users, and we use them as released and only to measure accuracy. The study collects no new data, involves no human subjects and reports no predictions about individuals. We are not aware of other concerns under the ICLR Code of Ethics.
\section*{Reproducibility statement}
Our code is available at \url{https://github.com/jeongwhanchoi/GadrPFN}. It contains the prior, the pretraining code, the inference code, the checkpoint of Table~\ref{tab:main} and the per-dataset inference settings behind its \ours{} column. One script runs the 28 benchmarks from one configuration file and reports the mean and standard deviation of each. Every split is drawn from a fixed seed as in Appendix~\ref{app:setup}, and every dataset is public, with its source named in the repository. The complete specification of the sampler of \S\ref{sec:prior} is in Appendix~\ref{app:spec}, the pretraining recipe in \S\ref{sec:training} and Appendix~\ref{app:arch}, the split protocol and the source of every copied baseline cell in Appendix~\ref{app:setup}, the per-dataset inference hyperparameters of Table~\ref{tab:main} and their search ranges in Appendix~\ref{app:hparams}, and the readings and budgets of the controlled comparisons in Appendix~\ref{app:relation}. The scripts behind the other tables will be added to the repository.

\clearpage

\bibliography{refs-arxiv}
\bibliographystyle{iclr2027_conference}

\clearpage
\appendix
\raggedbottom
\renewcommand{\contentsname}{Contents of the appendix}
\addtocontents{toc}{\protect\setcounter{tocdepth}{2}}
{\small\tableofcontents}

\section{Implementation details}
\label{app:arch}
\subsection{The prior}
\paragraph{\stp{1} Graph and state.} Both orders of \S\ref{sec:prior} are used, the graph-first order in most tasks. Most graphs come from degree-corrected or plain block models and the rest from other random graph generators, with a mean degree between $2$ and $40$. The edge homophily is drawn per task, and some block models connect each community mainly to one partner community. In most tasks the communities shift the causes of their nodes, and the causal model may average the state along the graph between its layers.
\paragraph{\stp{2} Graph neural diffusion for a time $T$.} Table~\ref{tab:terms} lists the terms of the flow in the prior and in the ADR layer. Each coefficient is drawn per task from a fixed mixture that includes zero, so a task uses only some of the terms. A negative diffusion coefficient sharpens the state against its neighbours, as the repulsive forces of graph neural diffusion do \citep{wang2023acmp,digiovanni2023energies}. With inertia the flow becomes a damped wave \citep{rusch2022graphcon}. In most tasks diffusion and advection act on only part of the columns of the state, as GraphPFN aggregates only a share of its channels.
\paragraph{\stp{3} Observation.} The separate label time applies to the labels cut from the target in the graph-first order. These labels are smoothed or sharpened for a time $T_y\sim U(0,T_{\max})$, or left unchanged. Appendix~\ref{app:spec} provides the complete specification of the sampler.
\begin{table}[H]
\centering\footnotesize
\setlength{\tabcolsep}{6pt}
\caption{\textbf{The terms of equation~(\ref{eq:adr}) in the prior and in the ADR layer.} The prior draws each coefficient per task, and the ADR layer learns it per channel.}
\label{tab:terms}
\begin{tabular}{@{}lll@{}}
\toprule
Term & Prior & ADR layer \\
\midrule
diffusion $-\alpha LZ$ & $\alpha$ positive, negative or zero & learned $\alpha$, $A_{\mathrm{att}}$ in place of $\Ahat$ \\
advection $\kappa VZ$ & $\kappa\ge0$, random antisymmetric edge velocities & learned $\kappa$, learned node potential \\
reaction $\beta r(Z)$ & Allen--Cahn, Zeldovich or band-pass form & Allen--Cahn and band-pass forms \\
restart $\gamma(Z_0-Z)$ & $\gamma\ge0$ & learned $\gamma$ \\
inertia & in some tasks & learned momentum \\
time & $T\sim U(0,1)$ & unit time, two steps \\
\bottomrule
\end{tabular}
\end{table}

\subsection{Complete specification of the prior}
\label{app:spec}

Tables~\ref{tab:spec-graph} and~\ref{tab:spec-flow} give the distributions of the sampler of \S\ref{sec:prior}. All draws are per task, except that the eight tasks of a step share the number of nodes and the context size, and ``$x$ ($p$)'' means the value $x$ with probability $p$. Appendix~\ref{app:prior-sens} retrains the model with other distributions.

\begin{table}[h]
\centering\footnotesize
\caption{\textbf{Distributions of \stp{1} Graph and state.}}
\label{tab:spec-graph}
\begin{tabular}{@{}l>{\raggedright\arraybackslash}p{0.577\textwidth}@{}}
\toprule
Quantity & Distribution \\
\midrule
\emph{Task} \\
Nodes $N$ & uniform integer in $[256,1024]$ \\
Context size & $\mathrm{round}(N\cdot U(0.05,0.9))$ \\
Features and classes & uniform integers in $[1,98]$ and $[2,20]$ \\
Order & graph first ($0.6$) or label first as in NodePFN ($0.4$) \\
\midrule
\emph{Graph} \\
Generator & degree-corrected SBM ($0.45$) \\
& SBM ($0.15$) \\
& kNN on the causes (graph first) or features (labels first) ($0.15$) \\
& union of degree-corrected SBM and kNN with half the mean degree and half the neighbours ($0.15$) \\
& Erd\H{o}s--R\'enyi ($0.10$) \\
Mean degree & log-uniform in $[2,40]$ \\
Communities (graph first) & uniform integer in $[2,20]$, sizes Dirichlet with concentration log-uniform in $[0.5,10]$ \\
Community homophily & $U(0.02,0.4)$ ($0.3$) or $U(0.4,0.98)$ ($0.7$) \\
Partner communities & in $30\%$ of the tasks each community links mainly to one partner community, and with probability $0.5$ also to a second \\
Degree propensity & Pareto with exponent $3.5-2u$ ($0.5$) or log-normal with $\sigma=0.3+0.9u$ ($0.5$), $u\sim U(0,1)$ \\
kNN neighbours & uniform integer in $[3,20]$ \\
Edge rewiring & none ($0.5$) or a fraction $U(0,0.2)$ ($0.5$) \\
\midrule
\emph{State} \\
Causal model & TabPFN's random MLP prior with every scale drawn from TabPFN's meta-distributions \\
Causes & drawn per column as in TabPFN's prior \\
Community shift of the causes (graph first) & none ($0.2$) or scale $U(0.2,2)$ ($0.8$) \\
Structural inputs (graph first) & the causal model also reads standardised log-degree and PageRank in $30\%$ of the tasks \\
Averaging layers (graph first) & $0$ ($0.25$) or $1$ ($0.35$) or $2$ ($0.25$) or $3$ ($0.15$), mixing weight $U(0.3,1)$, aggregation mean ($0.4$) or GCN ($0.4$) or sum ($0.2$) \\
Feature smoothing (labels first) & none ($0.5$) or $1$ to $3$ hops ($0.5$), with the mixing weight and aggregation of the averaging layers \\
Community offset of the target (graph first) & none ($0.4$) or a Gaussian offset per community with scale $U(0.3,3)$ ($0.6$) \\
\bottomrule
\end{tabular}
\end{table}

In the graph-first tasks, at one, two or three random layers of the causal model, with probabilities $0.47$, $0.33$ and $0.20$, the state follows the flow of equation~(\ref{eq:adr}) for an equal share of the time $T$. In the label-first tasks, the features depend on the graph only through the feature smoothing.

\begin{table}[h]
\centering\footnotesize
\caption{\textbf{Distributions of \stp{2} Graph neural diffusion.}}
\label{tab:spec-flow}
\begin{tabular}{@{}l>{\raggedright\arraybackslash}p{0.577\textwidth}@{}}
\toprule
Coefficient & Distribution \\
\midrule
Time $T$ & $U(0,1)$, split evenly over the flow layers \\
Diffusion $\alpha$ & $U(0.5,1)$ ($0.55$) or $U(-1,-0.3)$ ($0.30$) or $0$ ($0.15$) \\
Advection $\kappa$ & $0$ ($0.6$) or $U(0.3,1)$ ($0.4$) \\
Reaction $r$ & none ($0.4$) or Allen--Cahn ($0.2$) or Zeldovich ($0.15$) or band-pass ($0.25$) \\
Reaction strength $\beta$ & $U(0.1,1)$ \\
Restart $\gamma$ & $0$ ($0.5$) or $U(0,0.5)$ ($0.25$) or $U(0.5,2)$ ($0.25$) \\
Inertia $\epsilon$ & $0$ ($0.7$) or $U(0.5,2)$ ($0.3$), with damping $\delta\sim U(0,0.5)$ \\
Column scaling & in $70\%$ of the tasks, diffusion and advection are scaled per column, by $0$ with a probability drawn from $U(0,0.5)$ and otherwise by $U(0.25,1)$ \\
\bottomrule
\end{tabular}
\end{table}

\paragraph{Advection.} Each edge draws a random velocity, antisymmetric in direction, and a node receives the state of a neighbour when the velocity points towards it, normalised by its degree. The velocities are redrawn at every flow layer.

\paragraph{Reaction.} The Allen--Cahn and Zeldovich forms are $Z-Z^3$ and $Z^2-Z^3$ on the state clipped to $[-3,3]$, and the band-pass form is $(\hat A-\hat A^2)Z$, as in GREAD \citep{choi2023gread}. The band-pass form amplifies the components of the state on eigenvectors of $\hat A$ with eigenvalues between $0$ and $1$ and damps those with negative eigenvalues.

\paragraph{Integration.} The flow is integrated with explicit Euler steps whose number grows with the total rate of the linear terms, which are diffusion, advection, restart and the band-pass reaction, so that no step exceeds unit rate. With inertia the flow follows $\epsilon\ddot Z+\delta\dot Z=F(Z)$ from rest, each step updates the rate of change before the state, and the step is at most $0.1$. Over a graph-first task the number of steps is two at the median and at most twelve.

\paragraph{Observation.} In half of the graph-first tasks the labels are the communities mapped onto the classes. In half of these tasks a share $U(0,0.2)$ of the labels is redrawn at random. Otherwise the target is cut into classes at random values or at quantiles whose class proportions are Dirichlet with concentration log-uniform in $[0.5,20]$, and in the graph-first order it first flows with diffusion alone for its own time $T_y\sim U(0,1)$, with a diffusion coefficient drawn from the same three ranges as $\alpha$ with probabilities $0.5$, $0.3$ and $0.2$. In $20\%$ of the tasks a random share of the feature columns is made categorical.

\paragraph{Numerical safeguards.} The reaction clips the state to $[-3,3]$, and the features are standardised after a soft clip at four standard deviations. A task whose context and query nodes do not share their classes after a few redraws, or whose causal model diverges, is dropped from the loss.

\subsection{The network}
\paragraph{Rows and attention.} As in NodePFN, each node is represented by a row that embeds its features and, for context nodes, its label. The features are extended by the standardised log-degree and PageRank of the node. Self-attention lets each query row attend to the context rows, and the network has $30.9$\,M parameters (Appendix~\ref{app:cost}).
\paragraph{Heads.} Two classification heads map each query row to a distribution over the classes, and their outputs are averaged with a weight set per dataset at inference (Appendix~\ref{app:hparams}).
\paragraph{ADR layer.} The two integration steps carry a learned momentum, which corresponds to the inertia of the prior. The diffusivity $A_{\mathrm{att}}$ is an edge softmax over each node and its neighbours and starts close to the mean over them, and the velocity field of advection comes from a learned node potential. The coefficients are learned per channel (Table~\ref{tab:terms}).
\subsection{Pretraining}
\label{app:training}
Runs train for $60$ epochs of $1{,}024$ optimiser steps with eight tasks per step unless stated otherwise, so the final model is pretrained on $491{,}520$ synthetic tasks. Pretraining takes about five hours on one NVIDIA RTX A6000 GPU with $48$\,GB of memory. We use Muon for the weight matrices of the transformer blocks and AdamW for the other parameters, with a learning rate of $3\times10^{-4}$, a weight decay of $0.01$ and gradient clipping at $10$. The loss of \S\ref{sec:background} is summed over the two heads, with a weight of $0.5$ on the MLP head. The learning rate increases linearly over the first $1{,}000$ steps and then follows a cosine decay to zero.

\section{Relation to the existing priors}
\label{app:relation}
\begin{table}[H]
\centering\footnotesize
\setlength{\tabcolsep}{4pt}
\caption{\textbf{The three priors in the steps of \S\ref{sec:prior}.}}
\label{tab:criteria}
\begin{tabular}{@{}llll@{}}
\toprule
 & NodePFN's prior & GraphPFN's prior & \ours{} prior \\
\midrule
\stp{1} Order & labels first & graph first & either \\
\stp{1} Graph & homophilous block model & block model with attachment & block model \\
\stp{1} State & independent of the graph & channels partly aggregated & averaged on the graph \\
\stp{2} Graph neural diffusion & none ($T=0$) & one step per layer & every term, time $T$ \\
\stp{3} Labels & with the features & with the features & separate label time $T_y$ \\
\bottomrule
\end{tabular}
\end{table}
\paragraph{GraphPFN's aggregations in the flow.} In every layer of its causal model, GraphPFN's prior aggregates a random share $p$ of the channels over the neighbours with one of five aggregations (GCN, mean, min, max or attention), on a graph from a multi-level block model with preferential attachment. Only the GCN aggregation corresponds to the flow, as one step of diffusion alone without self loops (\S\ref{sec:design}), and the mean is the same step under row normalisation. Min, max and attention are not linear in the state, and none of the five is by itself a sharpening, transport or reaction term, although the causal model can combine their outputs with those of its other channels. The share $p$ determines how often the state is aggregated, whereas the time and the coefficients of the flow determine how far it moves.
\paragraph{Our prior with GraphPFN's aggregation.} This row of Table~\ref{tab:prior-q1} replaces the diffusion of our prior with these aggregations. Every layer of the causal model aggregates a share $p\in\{0,0.1,\dots,1\}$ of its channels with one of the five aggregations. The averaging and smoothing of \stp{1}, the flow of \stp{2} and the separate label time of \stp{3} are disabled. Like GraphPFN's prior, the causal model also takes the log-degree and the PageRank of each node as inputs, here in three quarters of the tasks. The graphs, the labels, the causal model and the task sizes remain those of our prior. We replace the diffusion rather than train on GraphPFN's whole prior, so that the comparison does not also change the graph generator and the causal model, which \S\ref{sec:coverage} compares separately.
\paragraph{Budgets and evaluation settings.} Each prior pretrains both networks at the budget of that network. NodePFN's network uses NodePFN's inputs and training recipe for $30$ epochs, and ours uses the recipe of Appendix~\ref{app:training} for $60$. The entry of NodePFN's prior on NodePFN's network is the released checkpoint of Table~\ref{tab:main}. The two existing priors are evaluated under NodePFN's released settings on both networks and the \ours{} prior under the per-dataset settings of Table~\ref{tab:main}, so that its entry on our network is the model of Table~\ref{tab:main} and the first row of Table~\ref{tab:ablation}. Appendix~\ref{app:prior-common} evaluates every prior under common settings.
\paragraph{Checks on the code.} At $T=T_y=0$ the sampler returns the same tasks as the sampler without the flow, bit for bit on $40$ seeds. One coarse Euler step with $|\alpha|T\le1$ matches the averaging layer of \stp{1}, column scales included, to $5\times10^{-7}$, which is the identity of \S\ref{sec:design}. The averaging layer uses $\Ahat=\tilde D^{-1/2}(A+I)\tilde D^{-1/2}$, and GraphPFN's GCN aggregation uses $D^{-1/2}AD^{-1/2}$ without self loops, as does the row of Table~\ref{tab:prior-q1} with its aggregation.

\section{Experimental setup in detail}
\label{app:setup}
\begin{figure}[H]
\centering\includegraphics[width=0.8\textwidth]{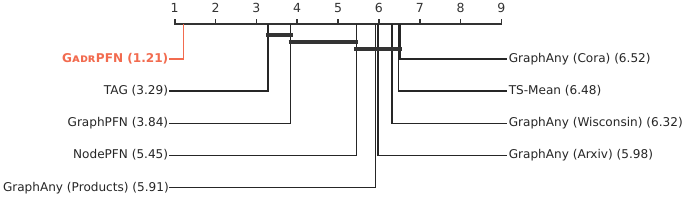}
\caption{\textbf{Critical difference diagram} of the nine in-context columns of Table~\ref{tab:main} over the 28 benchmarks. The axis is the average rank, and a bar joins models that the pairwise Wilcoxon test with a Holm adjustment over all pairs does not separate at $0.05$. The ranks use unrounded accuracies, so they differ slightly from those of Table~\ref{tab:main}.}
\label{fig:cd}
\end{figure}

\paragraph{Benchmarks.} The 28 graphs of Table~\ref{tab:main} are the 23 graphs of NodePFN's Table~1 \citep{choi2026nodepfn} and five further graphs of the GraphAny benchmark \citep{zhao2025graphany} (Wiki, BlogCatalog, LastFM Asia, FullCora and Roman-Empire)\footnote{\url{https://github.com/DeepGraphLearning/GraphAny} (MIT).}. Chameleon and Squirrel are the filtered graphs of \citet{platonov2023critical}, which come from the same release as their heterophily suite and Roman-Empire\footnote{\url{https://github.com/yandex-research/heterophilous-graphs} (MIT).}. The large graph ogbn-arxiv of GraphAny's benchmark is evaluated in Appendix~\ref{app:arxiv}.
\paragraph{Splits.} We use the public splits of a graph when they are provided, as GraphAny does. These are the standard split of Cora, Citeseer and Pubmed, the ten splits of \citet{pei2020geomgcn} for WebKB and Actor, the ten splits of \citet{platonov2023critical} for their suite, Roman-Empire and the filtered Chameleon and Squirrel, and the official splits of WikiCS. On the other graphs a seeded draw labels $20$ nodes per class and splits the rest evenly into validation and test nodes. Each number is the mean over five runs, on the first five public splits when a graph provides several, on five seeded draws when it provides none, and on the single public split of Cora, Citeseer and Pubmed. On Amazon-ratings, the first three splits are used for NodePFN and GraphPFN in Table~\ref{tab:main}, for the other models of Tables~\ref{tab:prior-q1}, \ref{tab:ablation} and~\ref{tab:prior-common}, and in Table~\ref{tab:cost} and Figures~\ref{fig:ctx} and~\ref{fig:scaling}.
\paragraph{Inference settings.} Two inference settings recur. \emph{NodePFN's released settings} are the per-dataset TSVD width, number of feature-smoothing steps and ensemble size that NodePFN releases together with its checkpoint, with fixed default settings on the five graphs that NodePFN did not evaluate. NodePFN in Table~\ref{tab:main}, the existing priors in Table~\ref{tab:prior-q1} and the appendix analyses that name these settings use them unchanged. The \emph{settings of Table~\ref{tab:main}} are the per-dataset settings of its \ours{} column (Appendix~\ref{app:hparams}), applied unchanged to every model or prior.
\paragraph{Baselines.} The marks of Table~\ref{tab:main} give the source of every cell.
\begin{itemize}[leftmargin=1.2em, itemsep=0pt, topsep=2pt]
\item $^\dagger$ Copied under the same protocol. The four GraphAny models come from NodePFN's Table~1 and, on the five further graphs, from the GraphAny paper. TS-Mean \citep{finkelshtein2025equivariance}\footnote{\url{https://github.com/benfinkelshtein/EquivarianceEverywhere} (MIT).} and TAG \citep{hayler2025tag} come from their shared table, whose official splits match ours, although it has no Cora and uses the unfiltered Chameleon and Squirrel. GraphAny (Cora) and GraphAny (Wisconsin) are trained on Cora and Wisconsin, respectively.
\item $^\P$ From Table~16 of \citet{lee2026viewspace}, which reproduces the GraphAny models, TS-Mean, TS-GAT and TAG on the filtered Chameleon and Squirrel under our splits, where the other copied cells come from the unfiltered graphs, and reports TAG on Cora, which TAG's table omits.
\item $^\S$ Cora is the training graph of TS-Mean, so its paper reports no held-out number there. The cell is our run of the authors' released code and WikiCS-trained model, as in their Table~2.
\item $^{*}$ GraphPFN \citep{eremeev2026graphpfn}\footnote{\url{https://github.com/yandex-research/graphpfn} (Apache-2.0).} runs in its in-context mode on the raw feature matrix. Its tabular backbone gives each node one token per pair of features, so on the eight graphs with wide features (Amazon-computer, Coauthor-CS, Coauthor-physics, Questions, Wiki, BlogCatalog, LastFM Asia, FullCora) the raw run exceeds a 48\,GB GPU, and these cells use PCA to 64 components, as its paper does for high-dimensional text features (its Appendix~D).
\item NodePFN \citep{choi2026nodepfn}\footnote{\url{https://github.com/jeongwhanchoi/NodePFN} (Apache-2.0).} is the released checkpoint under its released settings. Under our splits it averages $69.8$ on the $23$ graphs of its paper against the reported $71.2$, with most of the gap on Air-Brazil ($63.1$ against $75.4$), whose reported number comes from a different split.
\item $^{\circ}$ FullCora has $70$ classes, more than the $20$ class slots of the NodePFN and \ours{} checkpoints. Both read it through random partitions of its classes into the $20$ class slots.
\end{itemize}
\paragraph{Statistical comparison.}\label{app:stats} Table~\ref{tab:stats} tests the difference between \ours{} and each baseline in Table~\ref{tab:main} with the two-sided Wilcoxon signed-rank test on the 28 paired accuracies and a Holm adjustment over the eight baselines. A Friedman test over the nine columns rejects equal ranks ($\chi^2=100.5$, $p<10^{-17}$). In the critical difference diagram of Figure~\ref{fig:cd} \citep{demsar2006}, a bar joins models that the Wilcoxon--Holm procedure used by \citet{helli2024drift} does not separate at $0.05$ over all $36$ pairs, and no bar joins \ours{} to another model. The other paired comparisons in the appendix use the two-sided Wilcoxon signed-rank test over graphs.
\begin{table}[H]
\centering\footnotesize
\caption{\textbf{Paired tests on Table~\ref{tab:main}.} Benchmarks on which \ours{} outperforms, ties with or trails each baseline at the precision of Table~\ref{tab:main}, the mean gain in accuracy, and the Wilcoxon signed-rank $p$-value over the 28 paired accuracies with a Holm adjustment over the eight baselines.}
\label{tab:stats}
\input{tables/stat_tests}
\end{table}

\section{Inference settings}
\label{app:infer}

\subsection{Inference hyperparameters of Table~\ref{tab:main}}
\label{app:hparams}
Table~\ref{tab:hp-selected} lists, per dataset, the inference hyperparameters of the \ours{} column of Table~\ref{tab:main}. The search covers the reduction (none, PCA or truncated SVD), widths of $5$ to $300$ components, $0$ to $8$ smoothing steps, $1$ to $512$ ensemble members and MLP-head weights from $0$ to $1$. With a single ensemble member and the other settings unchanged, the mean accuracy is $73.8$. Appendix~\ref{app:one-member} also removes the smoothing under NodePFN's released settings.

\begin{table}[H]
\centering\small
\setlength{\tabcolsep}{5pt}
\caption{Inference hyperparameters of the \ours{} column of Table~\ref{tab:main}. Width is the number of components kept by the reduction, Smoothing is the number of feature-smoothing steps on the observed graph, and MLP weight is the weight of the MLP head when the two classification heads are averaged.}
\label{tab:hp-selected}
\input{tables/hp_selected}
\end{table}

\subsection{The three PFNs without selection and on further splits}
\label{app:no-selection}

\paragraph{Setup.} Table~\ref{tab:main} compares \ours{} at its per-dataset settings ($75.3$) with NodePFN and GraphPFN at their released or default settings ($68.2$ and $71.7$). Table~\ref{tab:no-selection} first compares the three PFNs without the per-dataset selection of \ours{}, where \ours{} and NodePFN use NodePFN's released settings and GraphPFN its default of ten members. It then evaluates them on five further splits (seeds $5$ to $9$) of the 25 graphs that have more than one split, which no selection used, once with NodePFN's released settings and once with the settings of Table~\ref{tab:main} frozen for \ours{}.

\begin{table}[h]
\centering\footnotesize
\caption{\textbf{The three PFNs without selection and on further splits.} Mean accuracy and average rank among the three PFNs. On the further splits NodePFN runs out of GPU memory on WikiCS, so its mean and all ranks use the other $24$ graphs.}
\label{tab:no-selection}
\setlength{\tabcolsep}{4pt}
\begin{tabular}{@{}llcccccc@{}}
\toprule
& & \multicolumn{3}{c}{Mean accuracy} & \multicolumn{3}{c}{Average rank} \\
\cmidrule(lr){3-5}\cmidrule(lr){6-8}
Splits & \ours{} settings & \ours{} & GraphPFN & NodePFN & \ours{} & GraphPFN & NodePFN \\
\midrule
Standard & NodePFN's released & \textbf{72.9} & 71.7 & 68.2 & \textbf{1.36} & 1.89 & 2.71 \\
Further & NodePFN's released & \textbf{72.3} & 71.9 & 66.6 & \textbf{1.46} & 1.71 & 2.83 \\
Further & Table~\ref{tab:main} frozen & \textbf{74.2} & 71.9 & 66.6 & \textbf{1.10} & 2.02 & 2.88 \\
\bottomrule
\end{tabular}
\end{table}

\paragraph{Result.} \ours{} has the highest mean accuracy and the best average rank in every row. With the settings of Table~\ref{tab:main} frozen, it is more accurate than GraphPFN on $22$ of $25$ further-split graphs ($p<0.001$) and than NodePFN on all $24$. With NodePFN's released settings, the difference from GraphPFN on these splits is not significant ($p=0.17$).

\subsection{Inference without smoothing or ensembles}
\label{app:one-member}

\paragraph{Setup.} Table~\ref{tab:one-member} runs each model with one ensemble member and no feature smoothing. Only the dimensionality reduction that a graph needs to fit the network is kept.

\begin{table}[h]
\centering\footnotesize
\caption{\textbf{One ensemble member without feature smoothing.} Mean accuracy over the 28 benchmarks. GraphPFN does not accept one member on the five graphs with more than ten classes, where it uses its smallest ensemble.}
\label{tab:one-member}
\begin{tabular}{lcc}
\toprule
Model & Released or default settings & One ensemble member without smoothing \\
\midrule
\ours{} & \textbf{72.9} & \textbf{72.6} \\
NodePFN & 68.2 & 61.3 \\
GraphPFN & 71.7 (ten members) & 68.6 (smallest ensemble) \\
\bottomrule
\end{tabular}
\end{table}

\paragraph{Result.} The accuracy of \ours{} changes from $72.9$ to $72.6$, while that of NodePFN drops from $68.2$ to $61.3$ and that of GraphPFN from $71.7$ to $68.6$. In this setting \ours{} is more accurate than NodePFN on all 28 graphs.

\section{Baselines outside the protocol of Table~\ref{tab:main}}
\label{app:full}
\paragraph{Graph foundation models.} Table~\ref{tab:main} includes the models that classify all 28 graphs from their labelled nodes, without node text and, except for GraphAny on its own training graph, without training on them. Looped NodePFN \citep{choi2027looped} replaces the layers of NodePFN with a single block applied repeatedly and selects the number of iterations for each graph from held-out labelled nodes. Graph foundation models pretrain on collections of real graphs. Some classify a new graph from its labelled nodes without tuning \citep{ma2026gilt,zhuo2026mfgia}, some tune prompts at test time or pretrain across domains without text \citep{jiang2026gfmate,yu2024mdgpt}, some align the feature spaces of different graphs \citep{eliasof2026allin,lee2026node4all,xia2026anygraph}, and some process node text with a language model \citep{liu2024ofa,tang2024graphgpt}. Other work studies which architecture \citep{chen2025autogfm,gutteridge2026goblin}, which geometry \citep{sun2025riemanngfm,sun2026graphglue} or what scale \citep{bechlerspeicher2026graphbff} transfers across graphs, and how far pretraining transfers \citep{wang2024score,wang2025gfmtransfer,li2026gfmood}. These models are compared under shared protocols of their own \citep{platonov2026fairgfm,bazhenov2025graphland}, and Appendix~\ref{app:glbench} compares \ours{} with the methods that use node text.
\paragraph{Models trained on the target graph.} Table~\ref{tab:main-trained} adds the supervised MLP, GCN and GAT of NodePFN's Table~1, RGVT \citep{lee2026viewspace}, whose encoder is fixed but whose predictor and recurrent depth are fitted on each graph's training and validation nodes, and Sigil-nc \citep{yomtov2026sigil}, which fits an MLP on each target graph's training labels on top of a Cora-pretrained encoder of structural interaction graphs. \ours{} trains on none of these graphs and has the best mean accuracy and average rank on both blocks.
\begin{table}[H]
\centering\footnotesize
\setlength{\tabcolsep}{4pt}
\caption{\ours{} against models trained on the target graph. MLP, GCN and GAT are as reported in NodePFN's Table~1 \citep{choi2026nodepfn}, RGVT is from \citet{lee2026viewspace} and Sigil-nc from \citet{yomtov2026sigil}, and the last two are blank where their papers do not report our version of a graph. Means and ranks are computed over the graphs reported in each column, and paired \ours{} is the mean of \ours{} on those graphs.}
\label{tab:main-trained}
\input{tables/main_trained}
\end{table}
\paragraph{Other models reported on some graphs.} Table~\ref{tab:main-partial} compares the three PFNs with MeanGNN, which is trained on each graph, TS-GAT \citep{finkelshtein2025equivariance} and the Cora-trained zero-shot model GOBLIN \citep{gutteridge2026goblin}, and leaves a cell blank where a paper does not report our version of the graph. Over the graphs each of them reports, \ours{} outperforms MeanGNN by $10.0\%$ on average ($25$ graphs), TS-GAT by $9.8\%$ ($27$) and GOBLIN by $9.1\%$ ($23$).

\begin{table}[!ht]
\centering\footnotesize
\setlength{\tabcolsep}{4pt}
\caption{The three PFNs against other models reported on some graphs. MeanGNN, which is trained on each graph, and TS-GAT are from \citet{finkelshtein2025equivariance}, the $^\P$ cells from \citet{lee2026viewspace} and GOBLIN from \citet{gutteridge2026goblin}, and cells are blank where our version of a graph is not reported. Means and ranks are computed over the graphs reported in each column, and paired \ours{} is the mean of \ours{} on those graphs.}
\label{tab:main-partial}
\input{tables/main_partial}
\end{table}

\section{Further comparisons}
\label{app:extra}
Each subsection follows the protocol of one benchmark and reports our runs of the three PFNs, with copied baseline numbers marked $^\dagger$. NodePFN is the released checkpoint and \ours{} the model of Table~\ref{tab:main}.

\subsection{Few-shot node classification under the ProG protocol}
\label{app:prog}
\begin{figure}[H]
\centering
\begin{subfigure}[b]{0.32\textwidth}\centering\includegraphics[width=\textwidth]{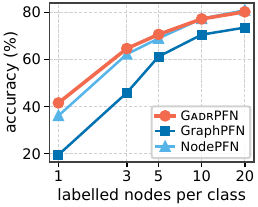}\caption{Cora}\end{subfigure}\hfill
\begin{subfigure}[b]{0.32\textwidth}\centering\includegraphics[width=\textwidth]{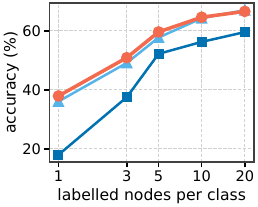}\caption{Citeseer}\end{subfigure}\hfill
\begin{subfigure}[b]{0.32\textwidth}\centering\includegraphics[width=\textwidth]{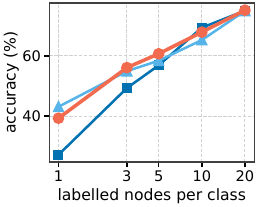}\caption{Pubmed}\end{subfigure}\\[4pt]
\begin{subfigure}[b]{0.32\textwidth}\centering\includegraphics[width=\textwidth]{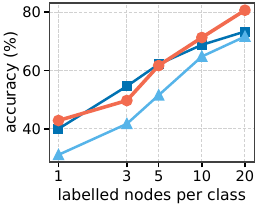}\caption{Wisconsin}\end{subfigure}\hfill
\begin{subfigure}[b]{0.32\textwidth}\centering\includegraphics[width=\textwidth]{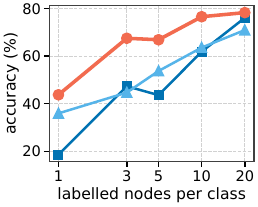}\caption{Texas}\end{subfigure}\hfill
\begin{subfigure}[b]{0.32\textwidth}\centering\includegraphics[width=\textwidth]{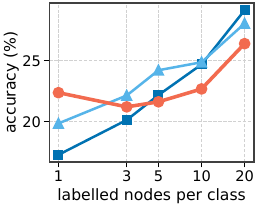}\caption{Actor}\end{subfigure}
\caption{\textbf{Accuracy against labelled nodes per class on each graph.} Mean over five draws under the ProG split protocol for the three models that classify without training on the target graph. Figure~\ref{fig:kshot-mean} is their mean over the six graphs.}
\label{fig:kshot}
\end{figure}

\paragraph{Protocol.} The ProG benchmark \citep{zi2024prog}\footnote{\url{https://github.com/sheldonresearch/ProG} (MIT).} evaluates its graph-prompt family with $k\in\{1,3,5\}$ labelled nodes per class. A random $90\%$ of the nodes forms the test set ($70\%$ on Wisconsin and Texas, which ProG's code uses when $90\%$ of the nodes is fewer than $1{,}000$), there is no validation set, and results are averaged over five draws. \ours{} uses NodePFN's released settings and selects no setting, as NodePFN and GraphPFN do. We draw the training nodes and the test nodes disjointly and add $k\in\{10,20\}$.
\paragraph{Baselines.} Table~\ref{tab:prog} copies ProG's node-classification results on the three citation graphs (its Tables~2, 7 and~9). Supervised is a GCN trained on the $k$ shots, Pre-train \& Fine-tune is a self-supervised GNN fine-tuned on them, and the other rows are its prompt-tuning methods. ProG reports Pre-train \& Fine-tune and each prompt method as the best of six pretraining variants. All but Supervised are pretrained on the target graph, and all are fitted on the $k$ shots by gradient descent, whereas the three PFNs receive the shots as context rows. We do not copy ProG's values on Wisconsin, Texas, Actor and ogbn-arxiv, where several cells exceed the highest fully supervised accuracies reported for these graphs.
\paragraph{Result.} With one labelled node per class \ours{} outperforms GraphPFN on all six graphs and NodePFN on five of them, all but Pubmed (Table~\ref{tab:prog-pfn}), and the supervised GCN on Cora and Citeseer (Table~\ref{tab:prog}). Figure~\ref{fig:kshot} shows the three PFNs at every budget.

\begin{table}[H]
\centering\footnotesize
\setlength{\tabcolsep}{4pt}
\caption{The three PFNs under the ProG protocol on six graphs with $1$ to $20$ labelled nodes per class. Each cell is the mean over five draws. Bold marks the best per column and shot and underline the runner-up.}
\label{tab:prog-pfn}
\input{tables/prog_pfn_shots}
\end{table}

\begin{table}[H]
\centering\footnotesize
\setlength{\tabcolsep}{4pt}
\caption{Few-shot node classification on the citation graphs under the ProG protocol \citep{zi2024prog}. Rows marked $^\dagger$ are copied from ProG's Tables~2, 7 and~9, where each cell except Supervised is the best of six pretraining variants. The PFN rows are our runs over five draws without training on the target graph. Bold marks the best per column and shot and underline the runner-up.}
\label{tab:prog}
\input{tables/prog_shots}
\end{table}

\subsection{Few-shot classification on the 28 benchmarks}
\label{app:fewshot28}

\paragraph{Setup.} Table~\ref{tab:fewshot28} applies the ProG protocol of Appendix~\ref{app:prog}, with $k$ labelled nodes per class, no validation set and five draws, to all 28 benchmarks. Every model uses fixed settings. \ours{} and NodePFN use NodePFN's released settings and GraphPFN its default of ten members.

\begin{table}[H]
\centering\footnotesize
\caption{\textbf{Few-shot classification on the 28 benchmarks.} Mean accuracy and average rank among the three PFNs.}
\label{tab:fewshot28}
\begin{tabular}{lccccc}
\toprule
Model & $k=1$ & $k=3$ & $k=5$ & Mean & Avg.\ rank \\
\midrule
\ours{} & \textbf{40.1} & \textbf{51.9} & \textbf{56.4} & \textbf{49.4} & \textbf{1.64} \\
NodePFN & 36.8 & 47.7 & 53.1 & 45.9 & 2.20 \\
GraphPFN & 30.5 & 50.7 & 55.4 & 45.7 & 2.16 \\
\bottomrule
\end{tabular}
\end{table}

\paragraph{Result.} \ours{} has the highest mean accuracy at every $k$, and its lead over GraphPFN is largest at $k=1$. Over all pairs of a graph and a budget, it is more accurate than NodePFN on $63$ of $84$ and than GraphPFN on $51$ of $83$. GraphPFN fails on Minesweeper at $k=1$, so its accuracy there is the mean over the other $27$ graphs, on which \ours{} reaches $39.5$. The mean and the average rank use the $83$ pairs where all three models have a result. GraphPFN uses PCA to $64$ dimensions on the eight graphs marked in Table~\ref{tab:main} and on Deezer at $k=3$ and $k=5$.

\subsection{Text-attributed graphs}
\label{app:glbench}
\paragraph{Protocol.} GLBench \citep{li2024glbench}\footnote{\url{https://github.com/NineAbyss/GLBench} (MIT).} evaluates methods that process the node texts with a language model. Table~\ref{tab:glbench} copies the accuracy columns of its Table~4 and adds our own runs of NodePFN, GraphPFN and \ours{} on the same files and masks. The supervised split of Cora, Citeseer and Pubmed is the same twenty labelled nodes per class as ours, with $500$ validation nodes and the rest as test, WikiCS uses its official split, and Reddit and Instagram use $10\%$ of the nodes for training.
\paragraph{Features.} \ours{} encodes the node texts with the frozen sentence encoder bge-base (110M parameters), whose $768$-dimensional CLS vector is the node's feature vector. Only this vector is given to the network, which does not see the text and is not fine-tuned, and the encoder is far smaller than the LLaMA2-7B model that six of the ten LLM-based methods run, while GIANT, OFA and GLEM use the 66M-parameter Sentence-BERT and PATTON the 110M-parameter BERT (GLBench's Table~6). The GNN rows of GLBench use GLBench's $128$-dimensional BERT-tiny vectors, and Table~\ref{tab:glbench} runs the three PFNs on both feature sets.
\paragraph{Arxiv.} Arxiv (169k nodes) exceeds the checkpoint in both ways of Appendix~\ref{app:arxiv}, since it has $40$ classes and a $91$k-node labelled set, and its cell is marked $^{\circ}$. \ours{} uses all 91k labelled nodes as context, just as the supervised rows train on them. NodePFN runs out of memory beyond $32{,}768$ context rows and uses a class-proportional sample of that size, and the table gives \ours{} at that context in parentheses beside its full-context cell. GraphPFN processes the whole graph at once and runs out of memory on Arxiv.
\paragraph{Result.} Among the methods of Table~\ref{tab:glbench}, \ours{} is the most accurate on Cora, Citeseer, WikiCS and Reddit and the runner-up on Pubmed. On Arxiv it is within $1\%$ of GCN, GAT and GraphSAGE trained on the same 91k labels. With the BERT-tiny vectors that the GNN rows use, \ours{} averages below GCN and GAT, so its lead over the GNN rows relies on the stronger encoder, whereas its lead over NodePFN and GraphPFN holds with either feature set.

\begin{table}[H]
\centering\footnotesize
\setlength{\tabcolsep}{3pt}
\caption{Accuracy under the supervised setting of GLBench \citep{li2024glbench} (its Table~4) with our runs of NodePFN, GraphPFN and \ours{} on the same masks. $^{\circ}$ marks Arxiv, decoded through random 20-slot class partitions with all its 91k labelled nodes as context for \ours{} and $32{,}768$ of them for NodePFN. The value in parentheses is \ours{} with the same $32{,}768$ context rows as NodePFN. Avg.\ and Rank are computed over the rows complete on all seven graphs. Bold marks the best per column and underline the runner-up.}
\label{tab:glbench}
\input{tables/glbench}
\end{table}

\subsection{Large-scale node classification}
\label{app:arxiv}
\paragraph{Protocol.} ogbn-arxiv has $169$k nodes, $40$ classes and, under the OGB split that GraphAny's benchmark adopts, $91$k labelled nodes, which the in-context models use as their context. Table~\ref{tab:arxiv} copies the models that classify the graph without training on it, namely the GraphAny models trained on other graphs \citep[Table~5]{zhao2025graphany}, TS-Mean and TS-GAT \citep[Table~1]{finkelshtein2025equivariance} and TAG \citep[Table~1]{hayler2025tag}. It adds the three PFNs, with \ours{} and NodePFN under the partition decoding below and GraphPFN under its own. GraphPFN needs at least five ensemble members for $40$ classes, and exceeds a $48$\,GB GPU with a single one, since each member processes the $169$k nodes at once. The lower block gives the models trained on the graph's $91$k labels, namely GraphAny trained on ogbn-arxiv, the GCN and GAT of GraphAny's table, MeanGNN, which TS-GNN trains on each graph, and the RGVT and Sigil-nc encoders with an MLP fitted on the target graph \citep{lee2026viewspace,yomtov2026sigil}. RGVT is itself pretrained on ogbn-arxiv.
\paragraph{Settings.} The graph exceeds the pretraining tasks in two ways. Its $40$ classes are decoded through random partitions into the $20$ class slots, as TabPFN and TAG do above their class limits. The whole $91$k-node context is used in full (Appendix~\ref{app:ctx}). The features are reduced to $25$ components and smoothed for two steps, with an ensemble of eight, and NodePFN uses the same decoding.
\begin{table}[H]
\centering\small
\caption{ogbn-arxiv under GraphAny's protocol (OGB split, $91$k labelled nodes as context). The upper two blocks classify the graph without training on it and are ranked together, and the lower block trains on it. $^\dagger$ marks copied numbers. Bold marks the best and underline the runner-up.}
\label{tab:arxiv}
\input{tables/arxiv_bar}
\end{table}

\section{Cost and scaling}
\label{app:costscale}
This appendix reports the inference cost and how accuracy changes with the labelled context and the amount of pretraining.

\subsection{Inference cost}
\label{app:cost}
\begin{figure}[!ht]
\centering
\begin{subfigure}[b]{0.46\textwidth}\centering\includegraphics[width=0.92\textwidth]{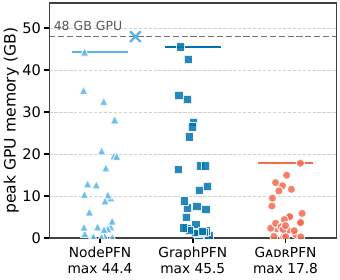}\caption{Peak GPU memory.}\label{fig:cost-mem}\end{subfigure}\hspace{0.04\textwidth}
\begin{subfigure}[b]{0.46\textwidth}\centering\includegraphics[width=0.92\textwidth]{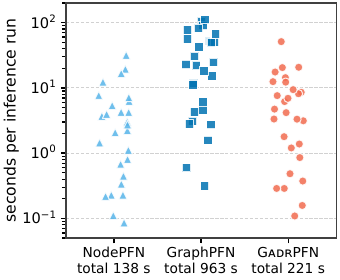}\caption{Time per inference run.}\label{fig:cost-time}\end{subfigure}
\caption{\textbf{Inference cost per benchmark.} One dot per benchmark of Table~\ref{tab:cost} for each PFN. (a) The bar marks the largest peak memory, which is printed under the name. The dashed line is the memory of the GPU, and the cross marks NodePFN on WikiCS, which exceeds it. (b) The total over the 28 graphs is printed under the name.}
\label{fig:cost}
\end{figure}

\paragraph{Setup.} Table~\ref{tab:cost} and Figure~\ref{fig:cost} report, for the three PFNs of Table~\ref{tab:main}, the time and the peak memory of one inference run on each of the 28 benchmarks. NodePFN and \ours{} run their checkpoints of Table~\ref{tab:main} under NodePFN's released settings and GraphPFN under its own, all on one 48\,GB A6000. A run comprises the graph normalisation, the feature smoothing and TSVD (GraphPFN uses its own preprocessing), the fit and the forward passes of the ensemble over every query node, excluding checkpoint loading. The time is the mean over five runs, and the memory is PyTorch's peak allocation over them, including the weights. None of the three trains on the graph, so this is their whole cost.
\paragraph{Model sizes.} The three models are of similar size. NodePFN has $29.0$\,M parameters, GraphPFN $20.1$\,M (a frozen LimiX backbone of $16.5$\,M with $3.6$\,M of graph adapters and MLPs) and \ours{} $30.9$\,M.
\paragraph{Result.} \ours{} processes all 28 graphs on one GPU with at most $17.8$\,GB, while NodePFN and GraphPFN exceed $24$\,GB on four and seven graphs, respectively, and NodePFN's released model, which builds dense per-graph operators, exceeds the GPU on WikiCS, where its cell of Table~\ref{tab:main} was computed on CPU (Figure~\ref{fig:cost-mem}). Over the 28 graphs it requires $221$ seconds, against $138$ for NodePFN and $963$ for GraphPFN, and it is faster than GraphPFN on $24$ of them (Figure~\ref{fig:cost-time}). GraphPFN takes the raw feature matrix as input, so on the graphs marked $^{*}$ it runs with the PCA-64 preprocessing that its paper uses, as in Table~\ref{tab:main} except on Amazon-ratings, where that table uses the raw features. Under the settings of Table~\ref{tab:main}, \ours{} takes $247$\,s in total and at most $15.0$\,GB and reaches $75.3$, against $221$\,s, $17.8$\,GB and $72.9$ under NodePFN's released settings.
\begin{table}[!ht]
\centering\footnotesize
\setlength{\tabcolsep}{4pt}
\caption{Inference cost on the benchmarks of Table~\ref{tab:main} under NodePFN's released settings. Time is in seconds per inference run and peak GPU memory in GB on one 48\,GB A6000. Context is the number of labelled nodes per split. $^{*}$ marks GraphPFN with PCA-64, used where the raw features exceed the GPU and on Amazon-ratings, $^{\circ}$ the $70$ classes decoded through class partitions, and ``--'' a run that exceeds the GPU. The last row sums the times and takes the maximum memory over the graphs a model runs on.}
\label{tab:cost}
\resizebox{\textwidth}{!}{\input{tables/cost}}
\end{table}

\subsection{Beyond the pretraining context length}
\label{app:ctx}
\begin{figure}[!ht]
\centering
\begin{subfigure}[b]{0.24\textwidth}\centering\includegraphics[width=\textwidth]{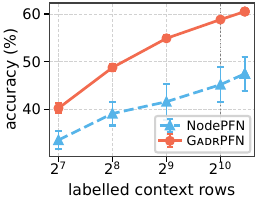}\caption{FullCora}\end{subfigure}\hfill
\begin{subfigure}[b]{0.24\textwidth}\centering\includegraphics[width=\textwidth]{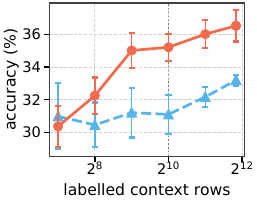}\caption{Actor}\end{subfigure}\hfill
\begin{subfigure}[b]{0.24\textwidth}\centering\includegraphics[width=\textwidth]{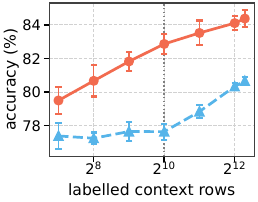}\caption{Minesweeper}\end{subfigure}\hfill
\begin{subfigure}[b]{0.24\textwidth}\centering\includegraphics[width=\textwidth]{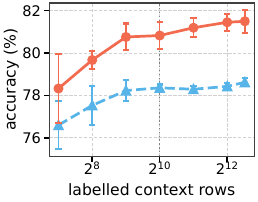}\caption{Tolokers}\end{subfigure}\\[4pt]
\begin{subfigure}[b]{0.24\textwidth}\centering\includegraphics[width=\textwidth]{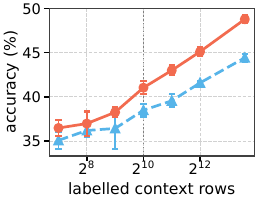}\caption{Amazon-ratings}\end{subfigure}\hfill
\begin{subfigure}[b]{0.24\textwidth}\centering\includegraphics[width=\textwidth]{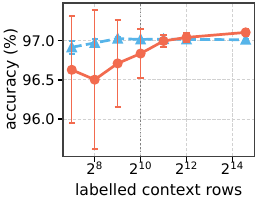}\caption{Questions}\end{subfigure}\hfill
\begin{subfigure}[b]{0.24\textwidth}\centering\includegraphics[width=\textwidth]{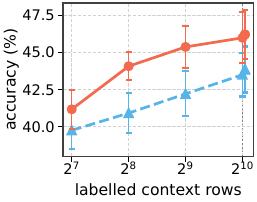}\caption{Squirrel}\end{subfigure}\hfill
\begin{subfigure}[b]{0.24\textwidth}\centering\includegraphics[width=\textwidth]{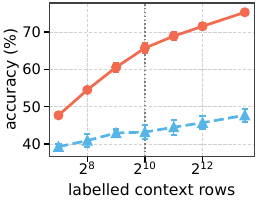}\caption{Roman-Empire}\end{subfigure}
\caption{\textbf{Accuracy against the number of labelled context rows.} The eight benchmarks whose labelled set exceeds the pretraining task size, with the mean and standard deviation over five runs under NodePFN's released settings. The dotted line is the pretraining task size of $1{,}024$ nodes.}
\label{fig:ctx}
\end{figure}

\paragraph{Setup.} Every pretraining task has at most $1{,}024$ nodes, so a context of $1{,}024$ labelled rows is the longest the network has seen. Eight benchmarks of Table~\ref{tab:main} exceed it, from Squirrel ($1{,}055$ labelled rows per split) and FullCora ($1{,}400$) to Roman-Empire ($11{,}331$), Amazon-ratings ($12{,}246$) and Questions ($24{,}460$). Figure~\ref{fig:ctx} caps the context of these graphs at $128$ to $4{,}096$ rows, drawn class-proportionally per split, and at the full labelled set, for \ours{} and the released NodePFN under NodePFN's released settings.
\paragraph{Result.} Accuracy does not fall beyond the pretraining length on any graph, and for \ours{} it rises faster than for NodePFN on graphs whose structure carries information about the labels. From $1{,}024$ rows to the full labelled set \ours{} gains $9.6\%$ on Roman-Empire, $7.8\%$ on Amazon-ratings and $1.5\%$ on Minesweeper, against $4.5\%$, $5.9\%$ and $3.0\%$ for NodePFN. Its lead over NodePFN widens with the context, from $8\%$ at $128$ rows to $28\%$ at the full set on Roman-Empire and from $7\%$ to $13\%$ on FullCora. The gains of Table~\ref{tab:main} on the graphs with many labels are obtained with contexts longer than any seen in pretraining.

\subsection{Pretraining length}
\label{app:scaling}
\begin{figure}[H]
\centering\includegraphics[height=3.6cm]{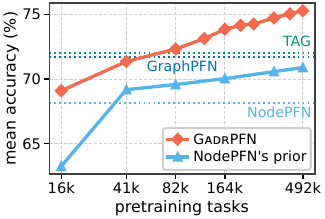}
\caption{\textbf{Accuracy over pretraining.} The network of Table~\ref{tab:main} on each prior, at the saved checkpoints of one run per prior. Mean accuracy on the 28 benchmarks under the settings selected for \ours{} in Table~\ref{tab:main}, with its baselines dotted.}
\label{fig:scaling}
\end{figure}

\paragraph{Setup.} The run behind Table~\ref{tab:main} pretrains on $491{,}520$ synthetic tasks. Figure~\ref{fig:scaling} evaluates every saved checkpoint of that run on the 28 benchmarks under the per-dataset settings of its Table~\ref{tab:main} column and plots the accuracy against the number of tasks seen, so that the last checkpoint gives that table. To separate the prior from the amount of pretraining, the same network is pretrained on NodePFN's prior with the same recipe (the run behind the NodePFN's-prior row of Table~\ref{tab:prior-q1}) and evaluated under the same settings at six of its checkpoints.
\paragraph{Result.} Accuracy rises with the number of tasks throughout the run and has not flattened at $491{,}520$, where the mean is $75.3$. After $16{,}384$ tasks (a thirtieth of the run) the model reaches $69.1$ and passes the released NodePFN, and after $81{,}920$ it reaches $72.3$ and passes GraphPFN and TAG (the strongest baseline of Table~\ref{tab:main}) with a sixth of the pretraining that the reported model uses. The gap between the two priors doubles over the run (\S\ref{sec:ablation}). On the heterophilous block, after $40{,}960$ tasks the network on NodePFN's prior gains $0.5\%$ and \ours{} gains $5.3\%$. \S\ref{sec:learn} shows what changes in the network over the same stretch.

\section{Comparison of the priors}
\label{app:priors}

\subsection{The priors of Table~\ref{tab:prior-q1} under common settings}
\label{app:prior-common}

\paragraph{Setup.} Table~\ref{tab:prior-q1} evaluates the two existing priors under NodePFN's released settings and the \ours{} prior under the settings of Table~\ref{tab:main} (Appendix~\ref{app:setup}). Table~\ref{tab:prior-common} applies each inference setting identically to every prior. On NodePFN's network the NodePFN-prior row is NodePFN's released checkpoint, and the two other priors are trained with NodePFN's inputs and training recipe for $30$ epochs (Appendix~\ref{app:relation}).

\begin{table}[!ht]
\centering\footnotesize
\caption{\textbf{Three priors on two networks under common inference settings.} Mean accuracy over all graphs and over the homophilous and heterophilous blocks.}
\label{tab:prior-common}
\begin{tabular}{lllccc}
\toprule
Network & Inference settings & Prior & All & Hom. & Het. \\
\midrule
Ours & NodePFN's released & NodePFN's prior & 70.2 & 73.0 & 65.9 \\
Ours & NodePFN's released & \ours{} w/ GraphPFN agg. & 72.7 & \textbf{75.0} & 69.2 \\
Ours & NodePFN's released & \ours{} prior & \textbf{72.9} & 74.9 & \textbf{69.8} \\
\midrule
Ours & Table~\ref{tab:main} & NodePFN's prior & 70.9 & 74.2 & 65.8 \\
Ours & Table~\ref{tab:main} & \ours{} w/ GraphPFN agg. & 74.4 & 77.4 & 69.8 \\
Ours & Table~\ref{tab:main} & \ours{} prior & \textbf{75.3} & \textbf{78.0} & \textbf{71.1} \\
\midrule
NodePFN's & NodePFN's released & NodePFN's prior & 68.2 & 71.6 & 63.0 \\
NodePFN's & NodePFN's released & \ours{} w/ GraphPFN agg. & \textbf{70.5} & \textbf{73.4} & 65.9 \\
NodePFN's & NodePFN's released & \ours{} prior & 70.4 & 73.1 & \textbf{66.4} \\
\bottomrule
\end{tabular}
\end{table}

\paragraph{Result.} The \ours{} prior improves over NodePFN's prior in every setting. On our network the mean increases from $70.2$ to $72.9$ under NodePFN's released settings and from $70.9$ to $75.3$ under the settings of Table~\ref{tab:main}. On NodePFN's network it increases from $68.2$ to $70.4$. The increase is largest on the heterophilous block. On our network it is more accurate on all $28$ graphs under the settings of Table~\ref{tab:main}, and on $25$ of $28$ under NodePFN's released settings ($p<10^{-6}$ in both). Compared with \ours{} w/ GraphPFN agg., the difference is significant under the settings of Table~\ref{tab:main} ($p=0.002$). It is not significant under NodePFN's released settings on our network ($p=0.35$) or on NodePFN's network ($p=0.70$). Table~\ref{tab:prior-graph} gives the results per graph.

\begin{table}[!ht]
\centering\scriptsize\setlength{\tabcolsep}{4pt}
\caption{\textbf{Per-graph accuracy of the three priors.} The means are those of Table~\ref{tab:prior-common}. The column ``w/ agg.''\ is the \ours{} prior with GraphPFN's aggregation, as in Table~\ref{tab:prior-q1}. Bold marks the best prior in each group of three.}
\label{tab:prior-graph}
\input{tables/prior_per_graph}
\end{table}

\subsection{Which part of the prior gives the gain}
\label{app:prior-parts}

\paragraph{Setup.} Table~\ref{tab:prior-parts} trains our network on each prior with the recipe of Appendix~\ref{app:training}. The upper block starts from our sampler with features independent of the graph, and each indented row adds a single change to it. The lower block removes one term from the complete prior.

\begin{table}[!ht]
\centering\footnotesize
\caption{\textbf{Priors between NodePFN's and ours on our network.} Mean accuracy over the 28 benchmarks with each inference setting applied to every prior. Bold marks the best prior in the upper block.}
\label{tab:prior-parts}
\begin{tabular}{lcc}
\toprule
Prior & NodePFN's released settings & Settings of Table~\ref{tab:main} \\
\midrule
NodePFN's prior & 70.2 & 70.9 \\
Our sampler with features independent of the graph & 71.6 & 73.3 \\
\quad + structural inputs only & 71.9 & 73.3 \\
\quad + smoothing of the features in \stp{1} only & 71.8 & 73.3 \\
\quad + averaging of the state in \stp{1} only & 72.5 & 74.5 \\
\quad + flow of \stp{2} and label time of \stp{3} only & 72.5 & 74.6 \\
\ours{} w/ GraphPFN agg.\ (Table~\ref{tab:prior-q1}) & 72.7 & 74.4 \\
\ours{} prior & \textbf{72.9} & \textbf{75.3} \\
\midrule
\quad without diffusion & 72.9 & 74.6 \\
\quad without advection & 72.5 & 74.7 \\
\quad without reaction & 72.6 & 74.7 \\
\quad without restart & 73.0 & 74.9 \\
\quad without inertia & 72.5 & 74.4 \\
\quad without the separate label time & 72.6 & 74.5 \\
\bottomrule
\end{tabular}
\end{table}

\paragraph{Result.} Under NodePFN's released settings, the gain comes from two steps. Our graph and label sampler adds $1.4$ over NodePFN's prior, and coupling the features to the graph by diffusion adds $1.3$ for the complete prior ($p<0.001$ for both). The averaging of \stp{1} alone, which is one Euler step of diffusion (\S\ref{sec:design}), adds about $0.9$, and so does the flow of \stp{2} with the label time of \stp{3} ($p<0.01$ for both). Structural inputs alone and the smoothing of \stp{1} alone give no significant gain.

Under the settings of Table~\ref{tab:main}, the \ours{} prior has a higher mean accuracy than every other row. It reaches $75.3$ against $74.4$ for the prior with GraphPFN's aggregation and is more accurate on $20$ of $28$ graphs. Removing any one term of the flow or the separate label time lowers the accuracy to between $74.4$ and $74.9$ ($p<0.01$ for each). Under NodePFN's released settings these removals change the accuracy by at most $0.4$, and no change is significant after Holm correction.

\subsection{Sensitivity to the distributions of the prior}
\label{app:prior-sens}
\paragraph{Setup.} Table~\ref{tab:prior-sens} reports the model retrained with the recipe of Appendix~\ref{app:training} under eleven changes of the prior. The ranges of the diffusion and advection coefficients and of the reaction strength are scaled with their mixture probabilities unchanged.

\begin{table}[!ht]
\centering\footnotesize
\caption{\textbf{Sensitivity to the prior.} Mean accuracy over the 28 benchmarks after retraining, with each inference setting applied to every prior.}
\label{tab:prior-sens}
\begin{tabular}{lcccc}
\toprule
& \multicolumn{3}{c}{Settings of Table~\ref{tab:main}} & NodePFN's released \\
\cmidrule(lr){2-4}\cmidrule(lr){5-5}
Prior change & All & Hom. & Het. & All \\
\midrule
\ours{} prior (reference) & \textbf{75.3} & \textbf{78.0} & \textbf{71.1} & 72.9 \\
Diffusion coefficient range scaled by $0.5$ & 74.9 & 77.9 & 70.2 & 72.9 \\
Diffusion coefficient range scaled by $2$ & 74.7 & 77.7 & 70.1 & 72.9 \\
Advection coefficient range scaled by $0.5$ & 74.8 & 77.6 & 70.4 & 73.1 \\
Advection coefficient range scaled by $2$ & 74.5 & 77.5 & 69.8 & 72.6 \\
Reaction strength range scaled by $0.5$ & 74.5 & 77.4 & 69.9 & 72.8 \\
Reaction strength range scaled by $2$ & 74.7 & 77.5 & 70.2 & 72.9 \\
Flow in half of the tasks & 74.7 & 77.6 & 70.1 & 72.7 \\
Column scaling in $35\%$ of the tasks instead of $70\%$ & 74.5 & 77.4 & 70.0 & 72.7 \\
Five graph generators in equal proportions & 74.7 & 77.8 & 70.0 & 72.9 \\
Maximum time $0.5$ instead of $1$ & 74.6 & 77.6 & 69.9 & 72.9 \\
Maximum time $2$ & 74.8 & 77.6 & 70.5 & 72.8 \\
\bottomrule
\end{tabular}
\end{table}

\paragraph{Result.} Under the settings of Table~\ref{tab:main}, the \ours{} prior gives the highest mean accuracy. Every change lowers it by at most $0.9$, with a larger decrease on the heterophilous block, and every changed prior remains above every baseline of Table~\ref{tab:main}. Under NodePFN's released settings, every change stays within $0.3$ of the \ours{} prior. In the tasks without inertia, scaling every coefficient by one factor gives the same flow as running it for a proportionally different time, so the rows on the maximum time also cover a common scale of all coefficients in these tasks. After $30$ epochs and under NodePFN's released settings, maximum times of $1$ and $5$ both reach $73.0$ on the $27$ graphs without FullCora.

\section{What each prior generates}
\label{app:plane}
\begin{figure}[H]
\centering
\includegraphics[width=\textwidth]{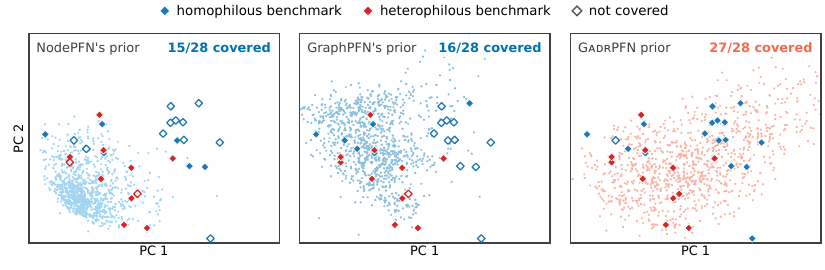}
\caption{\textbf{Coverage of the benchmarks by each prior.} Two principal components of the six statistics, with $1{,}000$ synthetic graphs per prior. The right panel is Figure~\ref{fig:cov}(b). A benchmark is filled when a synthetic graph lies closer to it than any other benchmark.}
\label{fig:cov-existing}
\end{figure}

\paragraph{Two statistics.} Figure~\ref{fig:plane}(a) positions each benchmark by two statistics computed on its full graph. We measure the feature smoothness of \citet{hou2020measuring} by $1-\mathcal{E}(X)$ instead of their $\lambda_f$, with $\mathcal{E}(X)=\mathrm{tr}(X^\top \bar LX)/\mathrm{tr}(X^\top X)$, which is the Dirichlet energy of the standardised features on the normalised Laplacian $\bar L$ without self loops. Adjusted label homophily \citep{platonov2023characterizing} is $h_{\mathrm{adj}}=(h-\sum_k\bar p_k^2)/(1-\sum_k\bar p_k^2)$, where $h$ is the edge homophily of $y$ on the undirected graph without self loops and $\bar p_k$ the share of edge endpoints in class $k$. It is close to $0$ for random labels regardless of the number and the sizes of the classes and $1$ for perfect agreement. The region of each prior in Figure~\ref{fig:plane}(a) is the convex hull of its $1{,}000$ synthetic graphs after the $0.5\%$ tails of each coordinate are removed.
\paragraph{Six statistics.} Figure~\ref{fig:cov-existing} and the lower block of Table~\ref{tab:proximity} describe a graph by six statistics of the graph with its features and labels. They are the edge label homophily, the feature smoothness above, the logarithm of the mean degree, the number of classes, the logarithm of the class imbalance (largest over smallest class) and the feature-structure coupling, which is the mean over feature columns of $|\mathrm{corr}(x,\Ahat x)|$. Each is standardised by its mean and standard deviation over the 28 benchmarks. Every prior contributes its first $1{,}000$ synthetic graphs. Ours and NodePFN's have $256$ to $1{,}024$ nodes as in pretraining. GraphPFN's graphs are sampled with the released prior code and pretraining configuration of GraphPFN, restricted to its classification tasks, and have about $1{,}000$ to $5{,}000$ nodes and a mean degree of up to a few hundred, as in its pretraining.
\paragraph{Measures.} Table~\ref{tab:proximity} adapts the global and local measures of \citet[Appendix~D]{xie2026cauker} to graphs, with one whole graph and its features and labels as one sample. The distribution gap is the sliced Wasserstein distance $\mathrm{SWD}_2$ between the synthetic graphs and the 28 benchmarks, which is the square root of the mean squared $2$-Wasserstein distance between their projections onto $512$ random unit directions. The nearest-graph distance is the distance from each benchmark to its closest synthetic graph, averaged over each block. It replaces CauKer's class-wise nearest-neighbour agreement, which requires labels shared by synthetic and real samples. A benchmark is covered when its nearest synthetic graph is closer than its nearest other benchmark, which is the coverage of \citet{naeem2020reliable} with one neighbour. The table averages five disjoint draws of $200$ synthetic graphs, so its coverage counts lie below those of the $1{,}000$ draws in Figure~\ref{fig:cov-existing}.
\paragraph{Counts behind \S\ref{sec:coverage}.} On the two statistics, the region of NodePFN's prior contains $8$ of the 28 benchmarks, that of GraphPFN's prior $14$ and that of the \ours{} prior all $28$. The graphs of NodePFN's prior lie near the vertical axis and fall below $h_{\mathrm{adj}}=0$ only through sampling noise. Every benchmark lies within $0.07$ of a synthetic graph of the \ours{} prior, against up to $0.27$ for NodePFN's and GraphPFN's, whose draws lie farthest from the coauthorship and co-purchase graphs, LastFM Asia and the WebKB graphs. On the six statistics the \ours{} prior covers $16$ of the 17 homophilous benchmarks and $27$ of all 28, against $6$ and $15$ for NodePFN's prior and $6$ and $16$ for GraphPFN's (Figure~\ref{fig:cov-existing}). Most homophilous benchmarks, whose features are smooth and whose labels follow the graph, lie outside the draws of each existing prior.
\begin{table}[H]
\centering\footnotesize
\setlength{\tabcolsep}{5pt}
\caption{\textbf{How close the synthetic graphs of each prior are to the 28 benchmarks.} Distances in the space of graph statistics, with the best prior in bold.}
\label{tab:proximity}
\input{tables/prior_proximity}
\end{table}

\section{What each prior teaches the network}
\label{app:genmatrix}
This appendix gives the settings of the two probes of \S\ref{sec:learn} and what they show beyond Figure~\ref{fig:learn}. Both probes examine the network of our architecture pretrained on NodePFN's prior and on ours (the two runs of Figure~\ref{fig:scaling}).
\paragraph{Probe graphs.} The six probe graphs are Cora, Citeseer and Coauthor-CS from the homophilous block and Chameleon, Roman-Empire and Amazon-ratings from the heterophilous one. Each graph is evaluated at the checkpoints after $2$, $5$, $10$, $20$, $40$ and $60$ epochs, in one forward pass on its first split, with $50$ feature components, no smoothing and one ensemble member.
\paragraph{Share of the ADR branch.} For each of blocks $2$ to $11$ the probe computes the norm of each residual branch's output relative to that of its input, averaged over nodes, and the share of the graph branch among the three, and then averages over blocks and graphs, with a band of one within-graph standard error. On twelve graphs, which add Pubmed, Amazon-photo, Squirrel, Actor, Texas and Minesweeper to the six, the share on the \ours{} prior is higher on every graph and also $1.4$ times that on NodePFN's prior at the end.
\paragraph{Non-linearity.} On a fixed sample of $2{,}048$ nodes, the affinity score of \citet{bouniot2025nonlinearity} compares the input and output of each block's activation, matching the official code to four decimals. Figure~\ref{fig:learn-nonlin} reports its median over the twelve blocks, averaged over the six probe graphs.

\end{document}

%% file: tables/main_arxiv.tex
\begin{tabular}{lccccccccc}
\toprule
Dataset & \shortstack{GraphAny\\[-3pt](Products)$^\dagger$} & \shortstack{GraphAny\\[-3pt](Arxiv)$^\dagger$} & \shortstack{GraphAny\\[-3pt](Wisconsin)$^\dagger$} & \shortstack{GraphAny\\[-3pt](Cora)$^\dagger$} & NodePFN & GraphPFN & TS-Mean$^\dagger$ & TAG$^\dagger$ & \textsc{GadrPFN} \\
\midrule
\multicolumn{10}{l}{\textit{homo.}} \\
Air-Brazil & 34.6\,$\pm$\,16.5 & 34.6\,$\pm$\,16.1 & 36.1\,$\pm$\,16.7 & 33.1\,$\pm$\,16.7 & 63.1\,$\pm$\,6.2 & \underline{73.8\,$\pm$\,8.2} & 39.2\,$\pm$\,5.7 & 73.1\,$\pm$\,4.0 & \textbf{80.8\,$\pm$\,7.7} \\
Air-Europe & 41.8\,$\pm$\,6.8 & 41.5\,$\pm$\,6.5 & 41.1\,$\pm$\,6.0 & 40.5\,$\pm$\,7.0 & 53.0\,$\pm$\,4.8 & \underline{58.6\,$\pm$\,2.9} & 35.9\,$\pm$\,6.9 & 55.4\,$\pm$\,2.3 & \textbf{60.8\,$\pm$\,3.6} \\
Air-USA & 43.6\,$\pm$\,2.1 & 43.6\,$\pm$\,1.8 & 43.9\,$\pm$\,1.4 & 43.5\,$\pm$\,1.4 & 60.6\,$\pm$\,1.6 & \underline{62.0\,$\pm$\,0.8} & 42.3\,$\pm$\,2.1 & 60.5\,$\pm$\,0.8 & \textbf{63.3\,$\pm$\,1.8} \\
Cora & 79.4\,$\pm$\,0.2 & 79.4\,$\pm$\,0.2 & 77.8\,$\pm$\,1.1 & 80.2\,$\pm$\,0.1 & 82.1\,$\pm$\,0.3 & 76.1\,$\pm$\,0.7 & 62.0\,$\pm$\,12.0$^\S$ & \textbf{83.5\,$\pm$\,0.4$^\P$} & \underline{82.2\,$\pm$\,0.2} \\
Citeseer & 67.9\,$\pm$\,0.3 & 68.3\,$\pm$\,0.2 & 67.5\,$\pm$\,0.4 & \underline{68.9\,$\pm$\,0.1} & 67.9\,$\pm$\,0.3 & 62.3\,$\pm$\,1.6 & 68.7\,$\pm$\,0.2 & 68.1\,$\pm$\,0.6 & \textbf{70.8\,$\pm$\,0.4} \\
Pubmed & 76.5\,$\pm$\,0.3 & 76.4\,$\pm$\,0.2 & 77.5\,$\pm$\,0.3 & 76.6\,$\pm$\,0.3 & 78.6\,$\pm$\,0.3 & 78.0\,$\pm$\,1.6 & 75.0\,$\pm$\,0.6 & \underline{79.0\,$\pm$\,0.4} & \textbf{80.8\,$\pm$\,0.3} \\
WikiCS & 75.0\,$\pm$\,0.5 & 75.0\,$\pm$\,0.6 & 73.8\,$\pm$\,0.8 & 74.4\,$\pm$\,0.7 & 76.0\,$\pm$\,0.8 & 78.6\,$\pm$\,0.7 & 74.2\,$\pm$\,2.1 & \underline{79.1\,$\pm$\,0.5} & \textbf{80.8\,$\pm$\,0.4} \\
Amazon-photo & \underline{90.6\,$\pm$\,0.8} & \underline{90.6\,$\pm$\,0.8} & 90.2\,$\pm$\,0.9 & 90.1\,$\pm$\,0.9 & 89.5\,$\pm$\,0.8 & 89.5\,$\pm$\,0.5 & 90.2\,$\pm$\,1.3 & 89.6\,$\pm$\,0.5 & \textbf{92.8\,$\pm$\,0.6} \\
Amazon-comp. & 82.9\,$\pm$\,1.2 & 83.0\,$\pm$\,1.2 & 82.0\,$\pm$\,1.1 & 83.0\,$\pm$\,1.2 & 79.5\,$\pm$\,1.0 & 84.1\,$\pm$\,0.9$^{*}$ & 81.4\,$\pm$\,1.2 & \underline{84.3\,$\pm$\,0.3} & \textbf{86.9\,$\pm$\,0.8} \\
DBLP & 70.6\,$\pm$\,1.0 & 70.9\,$\pm$\,0.9 & 70.1\,$\pm$\,0.8 & 71.7\,$\pm$\,0.9 & \underline{76.5\,$\pm$\,1.5} & 67.6\,$\pm$\,0.7 & 66.4\,$\pm$\,3.6 & 71.9\,$\pm$\,1.5 & \textbf{78.9\,$\pm$\,1.2} \\
Coauthor-CS & 90.5\,$\pm$\,0.5 & 90.5\,$\pm$\,0.6 & 90.8\,$\pm$\,0.6 & 90.5\,$\pm$\,0.6 & 90.9\,$\pm$\,0.5 & \underline{91.7\,$\pm$\,0.2$^{*}$} & 90.9\,$\pm$\,0.5 & 90.5\,$\pm$\,0.5 & \textbf{92.3\,$\pm$\,0.2} \\
Coauthor-phys. & \underline{92.7\,$\pm$\,0.5} & \underline{92.7\,$\pm$\,0.5} & 92.5\,$\pm$\,0.4 & \underline{92.7\,$\pm$\,0.5} & 92.3\,$\pm$\,0.8 & 91.5\,$\pm$\,1.0$^{*}$ & 92.6\,$\pm$\,0.6 & 92.3\,$\pm$\,0.3 & \textbf{93.1\,$\pm$\,0.2} \\
Deezer & 52.1\,$\pm$\,2.8 & 52.1\,$\pm$\,2.8 & 52.1\,$\pm$\,3.0 & 52.0\,$\pm$\,2.8 & 51.2\,$\pm$\,1.8 & \underline{53.7\,$\pm$\,1.5} & 52.3\,$\pm$\,2.5 & 53.0\,$\pm$\,1.6 & \textbf{55.2\,$\pm$\,0.6} \\
Wiki & 63.1\,$\pm$\,3.6 & 63.0\,$\pm$\,3.7 & 61.1\,$\pm$\,4.4 & 60.6\,$\pm$\,3.6 & 66.4\,$\pm$\,1.6 & \textbf{79.5\,$\pm$\,1.1$^{*}$} & 69.9\,$\pm$\,1.3 & 70.1\,$\pm$\,0.9 & \underline{75.0\,$\pm$\,1.2} \\
BlogCatalog & 74.7\,$\pm$\,3.2 & 73.6\,$\pm$\,3.0 & 77.7\,$\pm$\,1.9 & 72.5\,$\pm$\,3.2 & 63.4\,$\pm$\,2.4 & \underline{82.6\,$\pm$\,0.7$^{*}$} & 76.3\,$\pm$\,2.9 & 79.8\,$\pm$\,1.1 & \textbf{86.4\,$\pm$\,0.4} \\
LastFM Asia & 80.2\,$\pm$\,0.4 & 80.6\,$\pm$\,0.6 & 79.5\,$\pm$\,1.2 & 80.8\,$\pm$\,0.4 & 77.9\,$\pm$\,2.1 & 79.2\,$\pm$\,1.4$^{*}$ & 78.0\,$\pm$\,1.0 & \underline{85.5\,$\pm$\,0.3} & \textbf{85.9\,$\pm$\,0.4} \\
FullCora$^{\circ}$ & 57.1\,$\pm$\,0.4 & \underline{57.2\,$\pm$\,0.4} & 56.3\,$\pm$\,0.2 & 56.7\,$\pm$\,0.4 & 47.5\,$\pm$\,3.6 & 56.7\,$\pm$\,1.1$^{*}$ & 53.6\,$\pm$\,0.7 & 54.6\,$\pm$\,0.2 & \textbf{60.5\,$\pm$\,0.3} \\
\rowcolor{gray!10} Mean (homo.) & 69.02 & 69.00 & 68.83 & 68.69 & 71.55 & 74.45 & 67.58 & \underline{74.71} & \textbf{78.03} \\
\rowcolor{gray!10} Rank (homo.) & 5.56 & 5.38 & 6.26 & 5.97 & 5.82 & 4.53 & 6.53 & \underline{3.82} & \textbf{1.12} \\
\midrule
\multicolumn{10}{l}{\textit{hetero.}} \\
Cornell & 64.9\,$\pm$\,0.0 & 65.9\,$\pm$\,1.5 & 66.5\,$\pm$\,1.5 & 64.9\,$\pm$\,1.9 & 71.9\,$\pm$\,2.8 & 73.0\,$\pm$\,3.8 & 68.7\,$\pm$\,2.4 & \underline{75.1\,$\pm$\,2.2} & \textbf{77.8\,$\pm$\,1.1} \\
Texas & 73.5\,$\pm$\,3.0 & 73.0\,$\pm$\,2.7 & 73.5\,$\pm$\,1.2 & 71.9\,$\pm$\,1.5 & 74.6\,$\pm$\,6.5 & 69.5\,$\pm$\,21.8 & 73.5\,$\pm$\,4.0 & \underline{81.1\,$\pm$\,2.1} & \textbf{85.9\,$\pm$\,4.0} \\
Wisconsin & 65.9\,$\pm$\,2.2 & 65.1\,$\pm$\,3.2 & 71.8\,$\pm$\,6.0 & 61.2\,$\pm$\,5.1 & 80.0\,$\pm$\,6.1 & 82.7\,$\pm$\,4.7 & 61.2\,$\pm$\,11.4 & \underline{83.1\,$\pm$\,1.3} & \textbf{89.8\,$\pm$\,3.8} \\
Chameleon & 32.8\,$\pm$\,5.2$^\P$ & 32.7\,$\pm$\,4.8$^\P$ & 32.2\,$\pm$\,4.2$^\P$ & 32.2\,$\pm$\,4.1$^\P$ & 41.2\,$\pm$\,2.4 & \underline{46.7\,$\pm$\,2.5} & 43.8\,$\pm$\,4.0$^\P$ & 45.0\,$\pm$\,1.4$^\P$ & \textbf{50.4\,$\pm$\,4.2} \\
Actor & 29.0\,$\pm$\,0.6 & 28.6\,$\pm$\,0.2 & 29.5\,$\pm$\,0.6 & 27.9\,$\pm$\,0.2 & 33.2\,$\pm$\,0.3 & \textbf{38.0\,$\pm$\,1.3} & 28.1\,$\pm$\,0.9 & 31.2\,$\pm$\,0.2 & \underline{37.9\,$\pm$\,1.0} \\
Minesweeper & 80.3\,$\pm$\,0.2 & 80.3\,$\pm$\,0.1 & 80.1\,$\pm$\,0.1 & 80.5\,$\pm$\,0.1 & 80.7\,$\pm$\,0.3 & \underline{83.6\,$\pm$\,0.5} & 80.7\,$\pm$\,0.4 & \textbf{85.8\,$\pm$\,0.1} & \textbf{85.8\,$\pm$\,0.2} \\
Tolokers & 78.2\,$\pm$\,0.0 & 78.2\,$\pm$\,0.0 & 78.2\,$\pm$\,0.0 & 78.2\,$\pm$\,0.0 & 78.6\,$\pm$\,0.2 & \textbf{83.9\,$\pm$\,0.6} & 78.1\,$\pm$\,0.1 & \underline{82.8\,$\pm$\,0.1} & 82.4\,$\pm$\,0.6 \\
Amazon-ratings & 42.7\,$\pm$\,0.1 & 42.7\,$\pm$\,0.1 & 42.6\,$\pm$\,0.3 & 42.8\,$\pm$\,0.0 & 44.4\,$\pm$\,0.4 & \underline{48.7\,$\pm$\,0.4} & 42.3\,$\pm$\,1.4 & 44.3\,$\pm$\,0.3 & \textbf{50.6\,$\pm$\,0.7} \\
Questions & \underline{97.1\,$\pm$\,0.0} & \underline{97.1\,$\pm$\,0.0} & \underline{97.1\,$\pm$\,0.0} & \underline{97.1\,$\pm$\,0.0} & 97.0\,$\pm$\,0.0 & \textbf{97.3\,$\pm$\,0.0$^{*}$} & 97.0\,$\pm$\,0.0 & \underline{97.1\,$\pm$\,0.0} & \textbf{97.3\,$\pm$\,0.0} \\
Squirrel & 26.5\,$\pm$\,1.3$^\P$ & 25.9\,$\pm$\,1.1$^\P$ & 25.6\,$\pm$\,1.1$^\P$ & 24.9\,$\pm$\,1.7$^\P$ & 43.2\,$\pm$\,1.0 & \textbf{48.7\,$\pm$\,1.3} & 39.8\,$\pm$\,0.5$^\P$ & 46.3\,$\pm$\,1.0$^\P$ & \underline{48.2\,$\pm$\,2.6} \\
Roman-Empire & 64.7\,$\pm$\,0.8 & 64.2\,$\pm$\,1.1 & 64.1\,$\pm$\,0.8 & 64.2\,$\pm$\,0.6 & 47.7\,$\pm$\,1.8 & 69.6\,$\pm$\,0.6 & 66.4\,$\pm$\,1.0 & \underline{74.1\,$\pm$\,0.3} & \textbf{75.7\,$\pm$\,0.5} \\
\rowcolor{gray!10} Mean (hetero.) & 59.58 & 59.43 & 60.11 & 58.70 & 62.95 & 67.43 & 61.77 & \underline{67.82} & \textbf{71.10} \\
\rowcolor{gray!10} Rank (hetero.) & 6.18 & 6.73 & 6.73 & 7.32 & 4.73 & \underline{2.68} & 6.41 & 2.77 & \textbf{1.45} \\
\midrule
\rowcolor{gray!10} Mean (all 28) & 65.31 & 65.24 & 65.40 & 64.77 & 68.17 & 71.69 & 65.30 & \underline{72.01} & \textbf{75.31} \\
\rowcolor{gray!10} Rank (all 28) & 5.80 & 5.91 & 6.45 & 6.50 & 5.39 & 3.80 & 6.48 & \underline{3.41} & \textbf{1.25} \\
\bottomrule
\end{tabular}

%% file: tables/prior_q1.tex
\begin{tabular}{@{}lcccccc@{}}
\toprule
Network & \multicolumn{3}{c}{NodePFN's} & \multicolumn{3}{c}{Ours} \\
\cmidrule(lr){2-4}\cmidrule(lr){5-7}
Prior & All & Hom. & Het. & All & Hom. & Het. \\
\midrule
NodePFN's prior & 68.2 & 71.6 & 63.0 & 70.2 & 73.0 & 65.9 \\
\begin{tabular}[c]{@{}l@{}}\ours{} w/\\GraphPFN agg.\end{tabular} & 70.5 & 73.4 & 65.9 & 72.7 & 75.0 & 69.2 \\
\ours{} prior & 72.0 & 75.5 & 66.5 & 75.3 & 78.0 & 71.1 \\
\bottomrule
\end{tabular}

%% file: tables/ablation.tex
\begin{tabular}{@{}lc@{}}
\toprule
Network ablation & All \\
\midrule
\ours{} (full) & 75.3 \\
w/ GCN layer (NodePFN's) & 74.6 \\
w/o ADR layer & 71.6 \\
\bottomrule
\end{tabular}

%% file: tables/stat_tests.tex
\begin{tabular}{@{}lrrrr@{}}
\toprule
Baseline & Benchmarks & Ahead / tied / behind & Mean gain & $p$ (Holm) \\
\midrule
TAG & 28 & 25 / 1 / 2 & +3.3 & $<0.001$ \\
GraphPFN & 28 & 23 / 1 / 4 & +3.6 & $<0.001$ \\
NodePFN & 28 & 28 / 0 / 0 & +7.1 & $<0.001$ \\
GraphAny (Wisconsin) & 28 & 28 / 0 / 0 & +9.9 & $<0.001$ \\
GraphAny (Products) & 28 & 28 / 0 / 0 & +10.0 & $<0.001$ \\
TS-Mean & 28 & 28 / 0 / 0 & +10.0 & $<0.001$ \\
GraphAny (Arxiv) & 28 & 28 / 0 / 0 & +10.1 & $<0.001$ \\
GraphAny (Cora) & 28 & 28 / 0 / 0 & +10.5 & $<0.001$ \\
\bottomrule
\end{tabular}

%% file: tables/hp_selected.tex
\begin{tabular}{lccccc}
\toprule
Dataset & Reduction & Width & Smoothing & Ensemble & MLP weight \\
\midrule
\multicolumn{6}{l}{\textit{homo.}} \\
Air-Brazil & none & -- & 0 & 32 & 0.75 \\
Air-Europe & none & -- & 2 & 8 & 0.25 \\
Air-USA & none & -- & 8 & 32 & 0.25 \\
Cora & PCA & 15 & 1 & 8 & 0.5 \\
Citeseer & TSVD & 15 & 0 & 8 & 0.5 \\
Pubmed & TSVD & 15 & 0 & 32 & 0.75 \\
WikiCS & TSVD & 25 & 0 & 32 & 0.75 \\
Amazon-photo & TSVD & 15 & 0 & 32 & 0.75 \\
Amazon-comp. & TSVD & 25 & 0 & 4 & 0.25 \\
DBLP & TSVD & 15 & 1 & 32 & 0.75 \\
Coauthor-CS & TSVD & 25 & 0 & 32 & 0.25 \\
Coauthor-phys. & TSVD & 25 & 1 & 4 & 0.75 \\
Deezer & none & -- & 2 & 8 & 0.25 \\
Wiki & TSVD & 50 & 0 & 64 & 0.75 \\
BlogCatalog & TSVD & 15 & 0 & 8 & 0.5 \\
LastFM Asia & TSVD & 50 & 1 & 64 & 0.25 \\
FullCora$^{\circ}$ & TSVD & 50 & 2 & 8 & 0.5 \\
\midrule
\multicolumn{6}{l}{\textit{hetero.}} \\
Cornell & TSVD & 25 & 0 & 8 & 0.5 \\
Texas & TSVD & 20 & 0 & 32 & 0.75 \\
Wisconsin & TSVD & 25 & 0 & 32 & 0.25 \\
Chameleon & TSVD & 50 & 0 & 64 & 0.5 \\
Actor & TSVD & 16 & 0 & 120 & 0.14 \\
Minesweeper & none & -- & 1 & 28 & 0.74 \\
Tolokers & none & -- & 0 & 8 & 0 \\
Amazon-ratings & TSVD & 50 & 2 & 8 & 0.25 \\
Questions & TSVD & 50 & 0 & 8 & 0.75 \\
Squirrel & TSVD & 120 & 1 & 512 & 0 \\
Roman-Empire & TSVD & 50 & 0 & 32 & 0 \\
\bottomrule
\end{tabular}

%% file: tables/main_trained.tex
\begin{tabular}{lcccccc}
\toprule
Dataset & MLP$^\dagger$ & GCN$^\dagger$ & GAT$^\dagger$ & RGVT$^\dagger$ & Sigil-nc$^\dagger$ & \textsc{GadrPFN} \\
\midrule
\multicolumn{7}{l}{\textit{homo.}} \\
Air-Brazil & 23.1\,$\pm$\,5.8 & 42.3\,$\pm$\,8.0 & 57.7\,$\pm$\,14.8 & \underline{75.4\,$\pm$\,6.4} & 39.2\,$\pm$\,5.0 & \textbf{80.8\,$\pm$\,7.7} \\
Air-Europe & 21.2\,$\pm$\,2.3 & 41.9\,$\pm$\,3.6 & 32.5\,$\pm$\,8.4 & \underline{57.1\,$\pm$\,3.5} & 38.5\,$\pm$\,6.4 & \textbf{60.8\,$\pm$\,3.6} \\
Air-USA & 22.9\,$\pm$\,1.5 & 46.5\,$\pm$\,1.8 & 48.5\,$\pm$\,4.2 & \underline{57.5\,$\pm$\,1.3} & 48.2\,$\pm$\,3.4 & \textbf{63.3\,$\pm$\,1.8} \\
Cora & 48.4\,$\pm$\,0.6 & 81.4\,$\pm$\,0.7 & \underline{81.7\,$\pm$\,1.4} & \underline{81.7\,$\pm$\,1.1} & -- & \textbf{82.2\,$\pm$\,0.2} \\
Citeseer & 44.4\,$\pm$\,0.4 & 63.4\,$\pm$\,0.6 & 69.1\,$\pm$\,1.6 & \underline{70.1\,$\pm$\,1.5} & 53.7\,$\pm$\,2.2 & \textbf{70.8\,$\pm$\,0.4} \\
Pubmed & 69.5\,$\pm$\,1.8 & 76.6\,$\pm$\,0.3 & 77.3\,$\pm$\,0.6 & \underline{78.2\,$\pm$\,0.8} & 77.6\,$\pm$\,1.1 & \textbf{80.8\,$\pm$\,0.3} \\
WikiCS & 72.7\,$\pm$\,0.4 & 79.1\,$\pm$\,0.5 & 79.3\,$\pm$\,0.2 & 78.9\,$\pm$\,0.6 & \underline{79.5\,$\pm$\,0.4} & \textbf{80.8\,$\pm$\,0.4} \\
Amazon-photo & 68.2\,$\pm$\,0.9 & 91.9\,$\pm$\,0.8 & 91.9\,$\pm$\,1.1 & \underline{92.3\,$\pm$\,0.4} & 84.1\,$\pm$\,1.8 & \textbf{92.8\,$\pm$\,0.6} \\
Amazon-comp. & 58.3\,$\pm$\,3.0 & 85.8\,$\pm$\,0.9 & \textbf{87.0\,$\pm$\,0.5} & 84.1\,$\pm$\,1.8 & 72.8\,$\pm$\,2.6 & \underline{86.9\,$\pm$\,0.8} \\
DBLP & 56.3\,$\pm$\,0.6 & 73.0\,$\pm$\,2.2 & 73.9\,$\pm$\,1.4 & \underline{78.1\,$\pm$\,1.2} & 75.1\,$\pm$\,0.6 & \textbf{78.9\,$\pm$\,1.2} \\
Coauthor-CS & 85.9\,$\pm$\,0.9 & \underline{91.8\,$\pm$\,0.7} & 88.5\,$\pm$\,0.8 & \textbf{92.3\,$\pm$\,0.4} & 90.1\,$\pm$\,0.4 & \textbf{92.3\,$\pm$\,0.2} \\
Coauthor-phys. & 87.4\,$\pm$\,2.0 & \textbf{93.9\,$\pm$\,0.4} & 93.0\,$\pm$\,0.9 & \underline{93.2\,$\pm$\,0.5} & 92.8\,$\pm$\,0.4 & 93.1\,$\pm$\,0.2 \\
Deezer & 54.2\,$\pm$\,2.1 & 53.7\,$\pm$\,2.3 & \underline{56.0\,$\pm$\,3.8} & \textbf{56.2\,$\pm$\,1.4} & -- & 55.2\,$\pm$\,0.6 \\
Wiki & 63.8\,$\pm$\,1.8 & 70.1\,$\pm$\,1.5 & 59.6\,$\pm$\,4.2 & \underline{72.3\,$\pm$\,4.7} & 68.4\,$\pm$\,2.0 & \textbf{75.0\,$\pm$\,1.2} \\
BlogCatalog & 64.1\,$\pm$\,1.9 & 71.5\,$\pm$\,2.6 & 62.0\,$\pm$\,6.0 & \underline{81.4\,$\pm$\,2.8} & 68.8\,$\pm$\,1.1 & \textbf{86.4\,$\pm$\,0.4} \\
LastFM Asia & 57.4\,$\pm$\,0.9 & 81.9\,$\pm$\,1.1 & \underline{84.7\,$\pm$\,0.6} & -- & -- & \textbf{85.9\,$\pm$\,0.4} \\
FullCora$^{\circ}$ & 33.5\,$\pm$\,0.6 & \underline{61.1\,$\pm$\,0.2} & 59.0\,$\pm$\,0.6 & \textbf{63.3\,$\pm$\,0.8} & 57.1\,$\pm$\,0.4 & 60.5\,$\pm$\,0.3 \\
\midrule
\multicolumn{7}{l}{\textit{hetero.}} \\
Cornell & 67.6\,$\pm$\,5.1 & 35.1\,$\pm$\,6.5 & 35.1\,$\pm$\,3.5 & \underline{74.0\,$\pm$\,2.4} & 60.5\,$\pm$\,4.5 & \textbf{77.8\,$\pm$\,1.1} \\
Texas & 48.6\,$\pm$\,4.0 & 51.4\,$\pm$\,2.7 & 54.0\,$\pm$\,2.4 & \underline{78.9\,$\pm$\,2.3} & 62.7\,$\pm$\,6.5 & \textbf{85.9\,$\pm$\,4.0} \\
Wisconsin & 66.7\,$\pm$\,3.5 & 37.2\,$\pm$\,1.6 & 52.9\,$\pm$\,3.1 & \underline{78.0\,$\pm$\,4.5} & 71.8\,$\pm$\,8.3 & \textbf{89.8\,$\pm$\,3.8} \\
Chameleon & 38.9\,$\pm$\,2.2 & 41.3\,$\pm$\,3.0 & 39.8\,$\pm$\,2.1 & \underline{44.7\,$\pm$\,2.2} & -- & \textbf{50.4\,$\pm$\,4.2} \\
Actor & 34.0\,$\pm$\,0.8 & 28.6\,$\pm$\,0.7 & 27.3\,$\pm$\,0.2 & 32.7\,$\pm$\,1.3 & \underline{36.5\,$\pm$\,0.5} & \textbf{37.9\,$\pm$\,1.0} \\
Minesweeper & 80.0\,$\pm$\,0.0 & 81.1\,$\pm$\,0.4 & 80.1\,$\pm$\,0.0 & 80.0\,$\pm$\,0.0 & \underline{85.0\,$\pm$\,0.7} & \textbf{85.8\,$\pm$\,0.2} \\
Tolokers & 78.2\,$\pm$\,0.0 & 79.9\,$\pm$\,0.1 & 78.5\,$\pm$\,0.6 & 78.3\,$\pm$\,0.3 & \underline{80.7\,$\pm$\,0.7} & \textbf{82.4\,$\pm$\,0.6} \\
Amazon-ratings & 47.9\,$\pm$\,0.5 & 47.4\,$\pm$\,0.3 & 47.2\,$\pm$\,0.4 & 45.6\,$\pm$\,1.2 & \underline{48.5\,$\pm$\,2.4} & \textbf{50.6\,$\pm$\,0.7} \\
Questions & \textbf{97.3\,$\pm$\,0.1} & \underline{97.2\,$\pm$\,0.0} & 97.1\,$\pm$\,0.0 & 97.1\,$\pm$\,0.1 & 97.1\,$\pm$\,0.1 & \textbf{97.3\,$\pm$\,0.0} \\
Squirrel & 35.5\,$\pm$\,1.0 & 38.7\,$\pm$\,1.8 & 38.8\,$\pm$\,2.4 & \underline{41.8\,$\pm$\,2.1} & -- & \textbf{48.2\,$\pm$\,2.6} \\
Roman-Empire & 65.8\,$\pm$\,0.3 & 45.1\,$\pm$\,0.4 & 43.9\,$\pm$\,0.5 & 70.5\,$\pm$\,0.7 & \textbf{76.8\,$\pm$\,0.3} & \underline{75.7\,$\pm$\,0.5} \\
\midrule
\rowcolor{gray!10} Mean & 56.85 & 63.89 & 64.15 & \underline{71.62} & 68.07 & \textbf{75.31} \\
\rowcolor{gray!10} Paired \ours{} & 75.31 & 75.31 & 75.31 & 74.91 & 77.68 & -- \\
\rowcolor{gray!10} Rank & 5.04 & 3.82 & 4.02 & \underline{2.72} & 3.57 & \textbf{1.32} \\
\bottomrule
\end{tabular}

%% file: tables/main_partial.tex
\begin{tabular}{lcccccc}
\toprule
Dataset & MeanGNN$^\dagger$ & TS-GAT$^\dagger$ & GOBLIN$^\dagger$ & NodePFN & GraphPFN & \textsc{GadrPFN} \\
\midrule
\multicolumn{7}{l}{\textit{homo.}} \\
Air-Brazil & 32.3\,$\pm$\,7.5 & 36.9\,$\pm$\,10.0 & 50.8\,$\pm$\,9.6 & 63.1\,$\pm$\,6.2 & \underline{73.8\,$\pm$\,8.2} & \textbf{80.8\,$\pm$\,7.7} \\
Air-Europe & 39.1\,$\pm$\,6.4 & 38.4\,$\pm$\,6.3 & 41.2\,$\pm$\,4.0 & 53.0\,$\pm$\,4.8 & \underline{58.6\,$\pm$\,2.9} & \textbf{60.8\,$\pm$\,3.6} \\
Air-USA & 43.9\,$\pm$\,1.2 & 41.7\,$\pm$\,2.6 & 51.8\,$\pm$\,4.4 & 60.6\,$\pm$\,1.6 & \underline{62.0\,$\pm$\,0.8} & \textbf{63.3\,$\pm$\,1.8} \\
Cora & -- & -- & -- & \underline{82.1\,$\pm$\,0.3} & 76.1\,$\pm$\,0.7 & \textbf{82.2\,$\pm$\,0.2} \\
Citeseer & 65.1\,$\pm$\,1.3 & \underline{68.7\,$\pm$\,0.5} & 65.3\,$\pm$\,0.0 & 67.9\,$\pm$\,0.3 & 62.3\,$\pm$\,1.6 & \textbf{70.8\,$\pm$\,0.4} \\
Pubmed & 74.6\,$\pm$\,0.1 & 75.5\,$\pm$\,0.9 & 74.7\,$\pm$\,0.0 & \underline{78.6\,$\pm$\,0.3} & 78.0\,$\pm$\,1.6 & \textbf{80.8\,$\pm$\,0.3} \\
WikiCS & 72.0\,$\pm$\,1.7 & 73.2\,$\pm$\,2.5 & 63.4\,$\pm$\,0.4 & 76.0\,$\pm$\,0.8 & \underline{78.6\,$\pm$\,0.7} & \textbf{80.8\,$\pm$\,0.4} \\
Amazon-photo & 89.0\,$\pm$\,1.1 & \underline{89.7\,$\pm$\,1.2} & 88.9\,$\pm$\,1.3 & 89.5\,$\pm$\,0.8 & 89.5\,$\pm$\,0.5 & \textbf{92.8\,$\pm$\,0.6} \\
Amazon-comp. & 73.9\,$\pm$\,0.9 & 80.2\,$\pm$\,2.4 & 80.7\,$\pm$\,2.4 & 79.5\,$\pm$\,1.0 & \underline{84.1\,$\pm$\,0.9$^{*}$} & \textbf{86.9\,$\pm$\,0.8} \\
DBLP & 65.0\,$\pm$\,2.4 & 64.3\,$\pm$\,3.8 & 69.7\,$\pm$\,2.7 & \underline{76.5\,$\pm$\,1.5} & 67.6\,$\pm$\,0.7 & \textbf{78.9\,$\pm$\,1.2} \\
Coauthor-CS & 80.9\,$\pm$\,0.7 & 91.1\,$\pm$\,0.4 & 89.6\,$\pm$\,1.1 & 90.9\,$\pm$\,0.5 & \underline{91.7\,$\pm$\,0.2$^{*}$} & \textbf{92.3\,$\pm$\,0.2} \\
Coauthor-phys. & 79.0\,$\pm$\,1.1 & 92.2\,$\pm$\,0.6 & 89.6\,$\pm$\,1.6 & \underline{92.3\,$\pm$\,0.8} & 91.5\,$\pm$\,1.0$^{*}$ & \textbf{93.1\,$\pm$\,0.2} \\
Deezer & \underline{54.9\,$\pm$\,1.8} & 52.9\,$\pm$\,2.9 & -- & 51.2\,$\pm$\,1.8 & 53.7\,$\pm$\,1.5 & \textbf{55.2\,$\pm$\,0.6} \\
Wiki & 74.2\,$\pm$\,0.9 & 72.5\,$\pm$\,1.6 & 64.1\,$\pm$\,3.8 & 66.4\,$\pm$\,1.6 & \textbf{79.5\,$\pm$\,1.1$^{*}$} & \underline{75.0\,$\pm$\,1.2} \\
BlogCatalog & \underline{84.5\,$\pm$\,0.7} & 78.4\,$\pm$\,5.2 & 75.7\,$\pm$\,2.6 & 63.4\,$\pm$\,2.4 & 82.6\,$\pm$\,0.7$^{*}$ & \textbf{86.4\,$\pm$\,0.4} \\
LastFM Asia & 77.2\,$\pm$\,1.0 & 76.6\,$\pm$\,1.4 & -- & 77.9\,$\pm$\,2.1 & \underline{79.2\,$\pm$\,1.4$^{*}$} & \textbf{85.9\,$\pm$\,0.4} \\
FullCora$^{\circ}$ & 55.9\,$\pm$\,1.0 & 52.8\,$\pm$\,0.9 & 55.3\,$\pm$\,1.0 & 47.5\,$\pm$\,3.6 & \underline{56.7\,$\pm$\,1.1$^{*}$} & \textbf{60.5\,$\pm$\,0.3} \\
\midrule
\multicolumn{7}{l}{\textit{hetero.}} \\
Cornell & 63.8\,$\pm$\,1.5 & 71.3\,$\pm$\,4.5 & 67.6\,$\pm$\,0.0 & 71.9\,$\pm$\,2.8 & \underline{73.0\,$\pm$\,3.8} & \textbf{77.8\,$\pm$\,1.1} \\
Texas & 76.8\,$\pm$\,1.5 & 74.0\,$\pm$\,4.1 & \underline{78.4\,$\pm$\,0.0} & 74.6\,$\pm$\,6.5 & 69.5\,$\pm$\,21.8 & \textbf{85.9\,$\pm$\,4.0} \\
Wisconsin & 74.1\,$\pm$\,12.2 & 65.9\,$\pm$\,9.9 & 82.3\,$\pm$\,0.0 & 80.0\,$\pm$\,6.1 & \underline{82.7\,$\pm$\,4.7} & \textbf{89.8\,$\pm$\,3.8} \\
Chameleon & -- & 36.4\,$\pm$\,8.3$^\P$ & -- & 41.2\,$\pm$\,2.4 & \underline{46.7\,$\pm$\,2.5} & \textbf{50.4\,$\pm$\,4.2} \\
Actor & 32.0\,$\pm$\,0.3 & 28.8\,$\pm$\,2.1 & 25.4\,$\pm$\,0.1 & 33.2\,$\pm$\,0.3 & \textbf{38.0\,$\pm$\,1.3} & \underline{37.9\,$\pm$\,1.0} \\
Minesweeper & \underline{84.1\,$\pm$\,0.2} & 80.7\,$\pm$\,0.8 & 81.0\,$\pm$\,0.0 & 80.7\,$\pm$\,0.3 & 83.6\,$\pm$\,0.5 & \textbf{85.8\,$\pm$\,0.2} \\
Tolokers & 78.6\,$\pm$\,0.7 & 78.0\,$\pm$\,0.2 & 78.7\,$\pm$\,0.0 & 78.6\,$\pm$\,0.2 & \textbf{83.9\,$\pm$\,0.6} & \underline{82.4\,$\pm$\,0.6} \\
Amazon-ratings & 40.7\,$\pm$\,0.1 & 41.9\,$\pm$\,0.5 & 44.4\,$\pm$\,0.0 & 44.4\,$\pm$\,0.4 & \underline{48.7\,$\pm$\,0.4} & \textbf{50.6\,$\pm$\,0.7} \\
Questions & \underline{97.2\,$\pm$\,0.1} & 97.0\,$\pm$\,0.0 & 96.3\,$\pm$\,0.0 & 97.0\,$\pm$\,0.0 & \textbf{97.3\,$\pm$\,0.0$^{*}$} & \textbf{97.3\,$\pm$\,0.0} \\
Squirrel & -- & 35.8\,$\pm$\,3.3$^\P$ & -- & 43.2\,$\pm$\,1.0 & \textbf{48.7\,$\pm$\,1.3} & \underline{48.2\,$\pm$\,2.6} \\
Roman-Empire & 69.4\,$\pm$\,0.7 & 67.8\,$\pm$\,0.6 & 62.5\,$\pm$\,0.0 & 47.7\,$\pm$\,1.8 & \underline{69.6\,$\pm$\,0.6} & \textbf{75.7\,$\pm$\,0.5} \\
\midrule
\rowcolor{gray!10} Mean & 67.12 & 65.29 & 68.58 & 68.17 & \underline{71.69} & \textbf{75.31} \\
\rowcolor{gray!10} Paired \ours{} & 77.11 & 75.05 & 77.68 & 75.31 & 75.31 & -- \\
\rowcolor{gray!10} Rank & 4.42 & 4.44 & 4.41 & 3.73 & \underline{2.50} & \textbf{1.16} \\
\bottomrule
\end{tabular}

%% file: tables/prog_pfn_shots.tex
\begin{tabular}{lcccccc}
\toprule
Method & Cora & Citeseer & Pubmed & Wisconsin & Texas & Actor \\
\midrule
\multicolumn{7}{l}{\textit{1-shot}} \\
NodePFN & \underline{36.1\,$\pm$\,2.9} & \underline{36.1\,$\pm$\,5.4} & \textbf{43.1\,$\pm$\,10.2} & 31.1\,$\pm$\,7.6 & \underline{35.9\,$\pm$\,14.9} & \underline{19.9\,$\pm$\,1.8} \\
GraphPFN & 19.5\,$\pm$\,6.6 & 18.0\,$\pm$\,6.0 & 27.2\,$\pm$\,6.7 & \underline{40.0\,$\pm$\,17.7} & 18.6\,$\pm$\,8.2 & 17.3\,$\pm$\,4.1 \\
\textsc{GadrPFN} (ours) & \textbf{41.5\,$\pm$\,7.1} & \textbf{37.9\,$\pm$\,6.0} & \underline{39.3\,$\pm$\,9.4} & \textbf{42.9\,$\pm$\,14.2} & \textbf{43.8\,$\pm$\,18.4} & \textbf{22.4\,$\pm$\,2.4} \\
\midrule
\multicolumn{7}{l}{\textit{3-shot}} \\
NodePFN & \underline{62.2\,$\pm$\,5.3} & \underline{49.1\,$\pm$\,5.5} & \underline{54.9\,$\pm$\,7.2} & 41.7\,$\pm$\,8.3 & 44.7\,$\pm$\,9.0 & \textbf{22.1\,$\pm$\,2.1} \\
GraphPFN & 45.8\,$\pm$\,5.8 & 37.5\,$\pm$\,6.3 & 49.3\,$\pm$\,11.5 & \textbf{54.6\,$\pm$\,11.3} & \underline{47.3\,$\pm$\,17.3} & 20.1\,$\pm$\,1.7 \\
\textsc{GadrPFN} (ours) & \textbf{64.6\,$\pm$\,6.2} & \textbf{50.9\,$\pm$\,4.4} & \textbf{56.1\,$\pm$\,6.2} & \underline{49.7\,$\pm$\,7.5} & \textbf{67.5\,$\pm$\,3.3} & \underline{21.2\,$\pm$\,2.1} \\
\midrule
\multicolumn{7}{l}{\textit{5-shot}} \\
NodePFN & \underline{68.9\,$\pm$\,4.7} & \underline{57.7\,$\pm$\,3.5} & \underline{58.4\,$\pm$\,6.4} & 51.5\,$\pm$\,7.3 & \underline{53.8\,$\pm$\,6.4} & \textbf{24.2\,$\pm$\,1.7} \\
GraphPFN & 61.2\,$\pm$\,6.6 & 52.2\,$\pm$\,4.9 & 56.9\,$\pm$\,2.2 & \textbf{62.2\,$\pm$\,3.7} & 43.6\,$\pm$\,23.2 & \underline{22.2\,$\pm$\,1.0} \\
\textsc{GadrPFN} (ours) & \textbf{70.6\,$\pm$\,5.2} & \textbf{59.6\,$\pm$\,2.6} & \textbf{60.7\,$\pm$\,7.0} & \underline{61.7\,$\pm$\,2.8} & \textbf{66.9\,$\pm$\,4.7} & 21.6\,$\pm$\,3.1 \\
\midrule
\multicolumn{7}{l}{\textit{10-shot}} \\
NodePFN & \textbf{77.3\,$\pm$\,0.9} & \underline{64.3\,$\pm$\,1.3} & 65.3\,$\pm$\,5.4 & 64.8\,$\pm$\,3.9 & \underline{63.6\,$\pm$\,7.1} & \textbf{24.9\,$\pm$\,1.4} \\
GraphPFN & 70.5\,$\pm$\,2.2 & 56.3\,$\pm$\,5.2 & \textbf{69.4\,$\pm$\,2.1} & \underline{68.8\,$\pm$\,5.4} & 61.9\,$\pm$\,20.0 & \underline{24.7\,$\pm$\,2.2} \\
\textsc{GadrPFN} (ours) & \underline{77.2\,$\pm$\,0.7} & \textbf{64.6\,$\pm$\,1.7} & \underline{67.9\,$\pm$\,4.9} & \textbf{71.3\,$\pm$\,5.0} & \textbf{76.6\,$\pm$\,5.7} & 22.7\,$\pm$\,1.9 \\
\midrule
\multicolumn{7}{l}{\textit{20-shot}} \\
NodePFN & \textbf{80.9\,$\pm$\,1.7} & \textbf{67.0\,$\pm$\,0.4} & 74.9\,$\pm$\,2.0 & 71.7\,$\pm$\,4.6 & 70.9\,$\pm$\,7.1 & \underline{28.0\,$\pm$\,2.2} \\
GraphPFN & 73.5\,$\pm$\,2.9 & 59.6\,$\pm$\,2.1 & \underline{75.0\,$\pm$\,2.2} & \underline{73.4\,$\pm$\,2.9} & \underline{76.1\,$\pm$\,3.3} & \textbf{29.1\,$\pm$\,1.5} \\
\textsc{GadrPFN} (ours) & \underline{80.2\,$\pm$\,1.6} & \underline{66.6\,$\pm$\,0.7} & \textbf{75.2\,$\pm$\,2.3} & \textbf{80.7\,$\pm$\,2.8} & \textbf{78.3\,$\pm$\,5.2} & 26.4\,$\pm$\,1.8 \\
\bottomrule
\end{tabular}

%% file: tables/prog_shots.tex
\begin{tabular}{lccc}
\toprule
Method & Cora & Citeseer & Pubmed \\
\midrule
\multicolumn{4}{l}{\textit{1-shot}} \\
Supervised$^\dagger$ & 26.6\,$\pm$\,5.5 & 21.8\,$\pm$\,7.3 & 39.4\,$\pm$\,16.3 \\
Pre-train \& Fine-tune$^\dagger$ & 52.6\,$\pm$\,1.7 & 35.0\,$\pm$\,4.4 & 46.7\,$\pm$\,14.9 \\
GPPT$^\dagger$ & 43.1\,$\pm$\,9.4 & 37.3\,$\pm$\,6.2 & \underline{48.3\,$\pm$\,17.7} \\
All-in-one$^\dagger$ & 52.4\,$\pm$\,10.2 & 40.4\,$\pm$\,2.8 & 45.2\,$\pm$\,6.5 \\
Gprompt$^\dagger$ & \textbf{56.7\,$\pm$\,11.2} & \underline{53.2\,$\pm$\,10.9} & 39.7\,$\pm$\,15.3 \\
GPF$^\dagger$ & 38.6\,$\pm$\,5.4 & 31.2\,$\pm$\,8.1 & \textbf{50.0\,$\pm$\,8.9} \\
GPF-plus$^\dagger$ & \underline{55.8\,$\pm$\,10.3} & \textbf{59.7\,$\pm$\,11.9} & 46.6\,$\pm$\,19.0 \\
NodePFN & 36.1\,$\pm$\,2.9 & 36.1\,$\pm$\,5.4 & 43.1\,$\pm$\,10.2 \\
GraphPFN & 19.5\,$\pm$\,6.6 & 18.0\,$\pm$\,6.0 & 27.2\,$\pm$\,6.7 \\
\textsc{GadrPFN} (ours) & 41.5\,$\pm$\,7.1 & 37.9\,$\pm$\,6.0 & 39.3\,$\pm$\,9.4 \\
\midrule
\multicolumn{4}{l}{\textit{3-shot}} \\
Supervised$^\dagger$ & 37.8\,$\pm$\,9.2 & 35.2\,$\pm$\,6.9 & 57.3\,$\pm$\,4.6 \\
Pre-train \& Fine-tune$^\dagger$ & 52.0\,$\pm$\,2.8 & 45.1\,$\pm$\,2.1 & 65.4\,$\pm$\,3.0 \\
GPPT$^\dagger$ & 43.8\,$\pm$\,6.1 & 42.3\,$\pm$\,8.3 & 67.4\,$\pm$\,3.0 \\
All-in-one$^\dagger$ & 48.1\,$\pm$\,4.8 & 48.1\,$\pm$\,8.2 & 65.8\,$\pm$\,5.8 \\
Gprompt$^\dagger$ & \underline{63.8\,$\pm$\,5.8} & \underline{60.0\,$\pm$\,6.2} & 66.7\,$\pm$\,3.5 \\
GPF$^\dagger$ & 34.8\,$\pm$\,19.8 & 25.9\,$\pm$\,12.3 & \textbf{71.2\,$\pm$\,2.8} \\
GPF-plus$^\dagger$ & 56.4\,$\pm$\,5.4 & \textbf{72.5\,$\pm$\,5.6} & \underline{70.8\,$\pm$\,4.0} \\
NodePFN & 62.2\,$\pm$\,5.3 & 49.1\,$\pm$\,5.5 & 54.9\,$\pm$\,7.2 \\
GraphPFN & 45.8\,$\pm$\,5.8 & 37.5\,$\pm$\,6.3 & 49.3\,$\pm$\,11.5 \\
\textsc{GadrPFN} (ours) & \textbf{64.6\,$\pm$\,6.2} & 50.9\,$\pm$\,4.4 & 56.1\,$\pm$\,6.2 \\
\midrule
\multicolumn{4}{l}{\textit{5-shot}} \\
Supervised$^\dagger$ & 50.2\,$\pm$\,8.4 & 41.2\,$\pm$\,6.3 & 67.9\,$\pm$\,2.2 \\
Pre-train \& Fine-tune$^\dagger$ & 62.7\,$\pm$\,3.5 & 39.5\,$\pm$\,3.5 & \textbf{70.9\,$\pm$\,4.9} \\
GPPT$^\dagger$ & 52.0\,$\pm$\,3.4 & 45.8\,$\pm$\,7.4 & 67.0\,$\pm$\,3.7 \\
All-in-one$^\dagger$ & 30.4\,$\pm$\,13.5 & 27.9\,$\pm$\,10.6 & 46.2\,$\pm$\,15.8 \\
Gprompt$^\dagger$ & \underline{69.0\,$\pm$\,3.6} & \underline{66.1\,$\pm$\,1.6} & 67.9\,$\pm$\,2.1 \\
GPF$^\dagger$ & 35.4\,$\pm$\,1.0 & 25.1\,$\pm$\,3.0 & 69.0\,$\pm$\,4.0 \\
GPF-plus$^\dagger$ & 63.3\,$\pm$\,4.7 & \textbf{75.7\,$\pm$\,2.2} & \underline{69.6\,$\pm$\,4.3} \\
NodePFN & 68.9\,$\pm$\,4.7 & 57.7\,$\pm$\,3.5 & 58.4\,$\pm$\,6.4 \\
GraphPFN & 61.2\,$\pm$\,6.6 & 52.2\,$\pm$\,4.9 & 56.9\,$\pm$\,2.2 \\
\textsc{GadrPFN} (ours) & \textbf{70.6\,$\pm$\,5.2} & 59.6\,$\pm$\,2.6 & 60.7\,$\pm$\,7.0 \\
\bottomrule
\end{tabular}

%% file: tables/glbench.tex
\begin{tabular}{lccccccc@{\hspace{2.5\tabcolsep}}cc}
\toprule
Method & Cora & Citeseer & Pubmed & Arxiv & WikiCS & Reddit & Instagram & Avg. & Rank \\
\midrule
\multicolumn{10}{l}{\textit{GNN}} \\
GCN & \underline{82.1} & 69.8 & 79.1 & 72.2 & 80.3 & 63.2 & 65.8 & 73.2 & 6.6 \\
GAT & 80.3 & 68.8 & 76.9 & 71.8 & 79.7 & 62.0 & 65.4 & 72.1 & 9.7 \\
GraphSAGE & 79.9 & 68.2 & 76.8 & 71.9 & 79.9 & 58.5 & 65.1 & 71.5 & 11.2 \\
\multicolumn{10}{l}{\textit{PLM}} \\
Sent-BERT (22M) & 69.7 & 68.4 & 65.9 & 72.8 & 77.1 & 57.3 & 63.1 & 67.8 & 15.5 \\
BERT (110M) & 69.7 & 67.8 & 63.7 & 72.3 & 78.5 & 58.4 & 63.8 & 67.7 & 15.2 \\
RoBERTa (355M) & 69.7 & 68.2 & 71.2 & 72.9 & 78.7 & 57.2 & 63.6 & 68.8 & 14.6 \\
\multicolumn{10}{l}{\textit{LLM as enhancer}} \\
GIANT & 81.0 & 65.8 & 76.9 & 72.0 & 80.5 & 64.7 & 66.0 & 72.4 & 8.6 \\
TAPE & 81.0 & 66.1 & 79.9 & 73.0 & 82.3 & 60.7 & 65.8 & 72.7 & 7.7 \\
OFA & 75.2 & \underline{73.0} & 75.6 & 73.2 & 77.3 & 64.9 & 60.9 & 71.5 & 10.3 \\
ENGINE & 81.5 & 72.2 & 74.7 & \underline{75.0} & 81.2 & 63.2 & \textbf{67.6} & 73.6 & 5.1 \\
\multicolumn{10}{l}{\textit{LLM as predictor}} \\
InstructGLM & 69.1 & 51.9 & 71.3 & 39.1 & 45.7 & 55.8 & 57.9 & 55.8 & 20.3 \\
GraphText & 76.2 & 59.4 & 74.6 & 49.5 & 67.3 & 61.9 & 62.6 & 64.5 & 16.3 \\
GraphAdapter & 72.8 & 69.6 & 72.8 & 74.5 & 70.8 & 61.2 & 67.4 & 69.9 & 10.3 \\
LLaGA & 74.4 & 55.7 & 52.5 & 72.8 & 73.9 & 67.2 & 62.9 & 65.6 & 14.6 \\
\multicolumn{10}{l}{\textit{LLM as aligner}} \\
GLEM-GNN & \underline{82.1} & 71.2 & 81.7 & \textbf{76.4} & \underline{82.4} & 59.6 & 66.1 & \underline{74.2} & \underline{4.4} \\
GLEM-LLM & 73.8 & 68.8 & 79.2 & 74.0 & 80.2 & 58.0 & 65.0 & 71.3 & 9.9 \\
PATTON & 70.5 & 63.6 & \textbf{84.3} & 70.7 & 80.8 & 59.4 & 64.3 & 70.5 & 11.9 \\
\midrule
\multicolumn{10}{l}{\textit{PFNs with BERT-tiny features}} \\
NodePFN & 77.6 & 62.4 & 68.6 & 57.2$^{\circ}$ & 76.3 & 66.5 & 64.3 & 67.6 & 14.4 \\
GraphPFN & 69.3 & 61.8 & 58.5 & N/A & 77.7 & 69.7 & 65.7 & -- & -- \\
\textsc{GadrPFN} & 79.1 & 66.8 & 71.6 & 69.9$^{\circ}$ (68.5) & 80.0 & \underline{71.3} & 65.6 & 72.0 & 10.7 \\
\multicolumn{10}{l}{\textit{PFNs with bge-base features}} \\
NodePFN & 81.7 & 69.4 & 76.6 & 60.8$^{\circ}$ & 78.6 & 66.7 & 63.7 & 71.1 & 10.2 \\
GraphPFN & 78.5 & 72.3 & 73.1 & N/A & 81.9 & 71.1 & \underline{67.5} & -- & -- \\
\textsc{GadrPFN} & \textbf{82.4} & \textbf{73.3} & \underline{81.8} & 71.5$^{\circ}$ (70.8) & \textbf{83.1} & \textbf{71.4} & 67.1 & \textbf{75.8} & \textbf{3.4} \\
\bottomrule
\end{tabular}

%% file: tables/arxiv_bar.tex
\begin{tabular}{@{}llc@{}}
\toprule
Method & The 91k labels are its & Accuracy \\
\midrule
\multicolumn{3}{@{}l}{\textit{No training on the graph}} \\
GraphAny (Products)$^\dagger$ & context & 58.6\,$\pm$\,0.1 \\
GraphAny (Wisconsin)$^\dagger$ & context & 57.8\,$\pm$\,0.6 \\
GraphAny (Cora)$^\dagger$ & context & 58.6\,$\pm$\,0.1 \\
TS-Mean$^\dagger$ & context & 56.3\,$\pm$\,2.6 \\
TS-GAT$^\dagger$ & context & 53.1\,$\pm$\,2.0 \\
TAG$^\dagger$ & context & \underline{66.7\,$\pm$\,0.2} \\
\midrule
\multicolumn{3}{@{}l}{\textit{PFNs, $40$ classes decoded through sixteen $20$-slot partitions}} \\
\textsc{GadrPFN} (ours) & context & \textbf{71.0\,$\pm$\,0.1} \\
NodePFN & context & 64.5\,$\pm$\,2.9 \\
GraphPFN & context & out of memory ($48$\,GB) \\
\midrule
\multicolumn{3}{@{}l}{\textit{Trained on the graph (reference)}} \\
GraphAny (Arxiv)$^\dagger$ & training set & 58.7\,$\pm$\,0.2 \\
MeanGNN$^\dagger$ & training set & 50.9\,$\pm$\,0.4 \\
GCN$^\dagger$ & training set & 71.7\,$\pm$\,0.3 \\
GAT$^\dagger$ & training set & 73.7\,$\pm$\,0.1 \\
RGVT$^\dagger$ & training set & 70.3\,$\pm$\,0.3 \\
Sigil-nc$^\dagger$ & training set & 71.9\,$\pm$\,0.1 \\
\bottomrule
\end{tabular}

%% file: tables/cost.tex
\begin{tabular}{lrrrrrrrrr}
\toprule
Dataset & Nodes & Edges & Context & \multicolumn{2}{c}{NodePFN} & \multicolumn{2}{c}{GraphPFN} & \multicolumn{2}{c}{\textsc{GadrPFN}} \\
\cmidrule(lr){5-6} \cmidrule(lr){7-8} \cmidrule(lr){9-10}
 & & & & Time (s) & VRAM (GB) & Time (s) & VRAM (GB) & Time (s) & VRAM (GB) \\
\midrule
Air-Brazil & 131 & 1,003 & 80 & 0.2 & 0.4 & 0.3 & 0.6 & 0.4 & 0.4 \\
Air-Europe & 399 & 5,993 & 80 & 0.2 & 0.5 & 0.6 & 0.7 & 0.3 & 0.5 \\
Air-USA & 1,190 & 13,599 & 80 & 0.3 & 1.1 & 1.6 & 1.1 & 0.5 & 0.9 \\
Cora & 2,708 & 5,278 & 140 & 0.7 & 2.6 & 22.8 & 11.4 & 1.2 & 2.2 \\
Citeseer & 3,327 & 4,552 & 120 & 0.8 & 2.7 & 51.9 & 24.1 & 1.4 & 2.3 \\
Pubmed & 19,717 & 44,324 & 60 & 3.7 & 19.6 & 104 & 45.5 & 7.6 & 12.4 \\
WikiCS & 11,701 & 215,603 & 580 & -- & -- & 50.4 & 17.2 & 14.4 & 13.2 \\
Amazon-photo & 7,650 & 119,081 & 160 & 4.2 & 32.6 & 77.3 & 27.6 & 8.6 & 7.6 \\
Amazon-comp. & 13,752 & 245,861 & 200 & 2.2 & 2.2 & 15.2$^{*}$ & 4.9 & 3.3 & 1.8 \\
DBLP & 17,716 & 52,867 & 80 & 4.2 & 20.8 & 56.0 & 26.5 & 8.1 & 11.2 \\
Coauthor-CS & 18,333 & 81,894 & 300 & 7.7 & 28.2 & 22.0$^{*}$ & 6.8 & 12.2 & 11.6 \\
Coauthor-phys. & 34,493 & 247,962 & 100 & 19.4 & 9.6 & 42.2$^{*}$ & 12.3 & 20.7 & 3.5 \\
Deezer & 28,281 & 92,752 & 40 & 6.3 & 35.2 & 66.6 & 42.6 & 12.5 & 17.8 \\
Wiki & 2,405 & 11,596 & 340 & 1.1 & 4.1 & 4.6$^{*}$ & 1.3 & 1.8 & 2.7 \\
BlogCatalog & 5,196 & 171,743 & 120 & 12.3 & 44.4 & 11.7$^{*}$ & 2.3 & 17.5 & 9.5 \\
LastFM Asia & 7,624 & 27,806 & 360 & 7.1 & 10.3 & 11.1$^{*}$ & 3.2 & 9.4 & 5.0 \\
FullCora$^{\circ}$ & 19,793 & 63,421 & 1,400 & 31.7 & 6.2 & 24.7$^{*}$ & 7.1 & 51.2 & 3.7 \\
\midrule
Cornell & 183 & 277 & 87 & 0.1 & 0.2 & 3.1 & 1.7 & 0.1 & 0.2 \\
Texas & 183 & 279 & 87 & 0.1 & 0.3 & 2.8 & 1.7 & 0.2 & 0.3 \\
Wisconsin & 251 & 450 & 120 & 0.2 & 0.4 & 4.3 & 2.4 & 0.3 & 0.3 \\
Chameleon & 890 & 8,854 & 440 & 0.4 & 2.7 & 18.1 & 7.5 & 0.9 & 2.0 \\
Actor & 7,600 & 26,659 & 3,648 & 3.0 & 10.4 & 89.6 & 33.9 & 4.7 & 5.1 \\
Minesweeper & 10,000 & 39,402 & 5,000 & 4.0 & 12.9 & 2.7 & 1.3 & 6.2 & 5.9 \\
Tolokers & 11,758 & 519,000 & 5,879 & 2.1 & 16.7 & 6.1 & 1.6 & 4.2 & 3.7 \\
Amazon-ratings & 24,492 & 93,050 & 12,246 & 5.4 & 8.9 & 30.6$^{*}$ & 8.8 & 6.9 & 4.4 \\
Questions & 48,921 & 153,540 & 24,460 & 2.7 & 2.1 & 82.1$^{*}$ & 17.2 & 3.1 & 1.8 \\
Squirrel & 2,223 & 46,998 & 1,055 & 1.4 & 12.7 & 49.1 & 16.3 & 3.3 & 3.0 \\
Roman-Empire & 22,662 & 32,927 & 11,331 & 16.7 & 19.5 & 111 & 33.0 & 20.5 & 15.0 \\
\midrule
All 28 graphs, total / max & & & & 138 & 44.4 & 963 & 45.5 & 221 & 17.8 \\
\bottomrule
\end{tabular}

%% file: tables/prior_per_graph.tex
\begin{tabular}{l*{9}{c}}
\toprule
Network & \multicolumn{6}{c}{Ours} & \multicolumn{3}{c}{NodePFN's} \\
\cmidrule(lr){2-7}\cmidrule(lr){8-10}
Settings & \multicolumn{3}{c}{NodePFN's released} & \multicolumn{3}{c}{Table~\ref{tab:main}} & \multicolumn{3}{c}{NodePFN's released} \\
\cmidrule(lr){2-4}\cmidrule(lr){5-7}\cmidrule(lr){8-10}
Prior & NodePFN's & w/ agg. & \ours{} & NodePFN's & w/ agg. & \ours{} & NodePFN's & w/ agg. & \ours{} \\
\midrule
Air-Brazil & 68.5 & \textbf{76.2} & 75.4 & 66.2 & 76.2 & \textbf{80.8} & 63.1 & \textbf{63.8} & 60.8 \\
Air-Europe & 53.6 & \textbf{59.1} & 58.5 & 58.1 & 58.9 & \textbf{60.8} & 53.0 & \textbf{56.9} & 56.2 \\
Air-USA & 58.9 & \textbf{61.7} & 61.6 & 59.9 & 62.2 & \textbf{63.3} & 60.6 & 60.9 & \textbf{61.1} \\
Cora & \textbf{80.7} & 80.3 & 80.3 & 80.8 & \textbf{82.6} & 82.2 & \textbf{82.1} & 81.0 & 81.2 \\
Citeseer & 67.0 & \textbf{69.4} & 69.1 & 63.3 & 69.8 & \textbf{70.8} & 67.9 & \textbf{68.8} & 68.7 \\
Pubmed & 78.2 & 79.1 & \textbf{79.3} & 79.1 & \textbf{81.4} & 80.8 & 78.6 & \textbf{79.1} & 78.6 \\
WikiCS & 78.9 & 79.5 & \textbf{79.6} & 78.6 & \textbf{80.8} & \textbf{80.8} & 76.0 & \textbf{78.6} & 78.4 \\
Amazon-photo & 90.2 & 90.4 & \textbf{90.6} & 90.8 & 92.3 & \textbf{92.8} & 89.5 & \textbf{89.9} & 89.8 \\
Amazon-comp. & 84.6 & 85.0 & \textbf{85.4} & 80.9 & 86.5 & \textbf{86.9} & 79.5 & \textbf{82.3} & \textbf{82.3} \\
DBLP & 75.4 & \textbf{77.6} & 77.4 & 75.7 & \textbf{79.2} & 78.9 & 76.5 & \textbf{76.9} & \textbf{76.9} \\
Coauthor-CS & 91.0 & 91.7 & \textbf{91.8} & 89.0 & \textbf{92.4} & 92.3 & 90.9 & \textbf{91.5} & 91.4 \\
Coauthor-phys. & 92.5 & \textbf{92.7} & \textbf{92.7} & 91.4 & 93.0 & \textbf{93.1} & 92.3 & \textbf{93.1} & 92.9 \\
Deezer & \textbf{52.6} & \textbf{52.6} & 52.4 & 52.5 & \textbf{55.6} & 55.2 & 51.2 & 51.9 & \textbf{52.1} \\
Wiki & \textbf{69.4} & 68.6 & 69.2 & 74.1 & 73.9 & \textbf{75.0} & 66.4 & \textbf{67.6} & 67.5 \\
BlogCatalog & 58.6 & \textbf{64.9} & 63.8 & 81.9 & 85.3 & \textbf{86.4} & 63.4 & \textbf{63.5} & 62.7 \\
LastFM Asia & 83.7 & 85.3 & \textbf{85.4} & 81.7 & 85.5 & \textbf{85.9} & 77.9 & \textbf{84.0} & \textbf{84.0} \\
FullCora$^{\circ}$ & 56.6 & 60.4 & \textbf{60.5} & 56.6 & 60.4 & \textbf{60.5} & 47.5 & \textbf{58.2} & 57.8 \\
\midrule
Cornell & 74.1 & 75.7 & \textbf{77.3} & 72.4 & 73.5 & \textbf{77.8} & 71.9 & 74.1 & \textbf{75.1} \\
Texas & 77.3 & 83.8 & \textbf{84.1} & 78.1 & 83.8 & \textbf{85.9} & 74.6 & \textbf{81.1} & 80.3 \\
Wisconsin & 79.6 & \textbf{87.8} & \textbf{87.8} & 79.2 & 88.2 & \textbf{89.8} & 80.0 & 82.7 & \textbf{84.3} \\
Chameleon & 45.7 & 47.9 & \textbf{48.8} & 47.3 & 49.2 & \textbf{50.4} & 41.2 & 44.2 & \textbf{45.4} \\
Actor & 35.9 & 35.7 & \textbf{36.5} & 36.0 & 37.0 & \textbf{37.9} & 33.2 & 35.2 & \textbf{35.3} \\
Minesweeper & 82.2 & \textbf{84.9} & 84.4 & 83.6 & \textbf{85.9} & 85.8 & 80.7 & 80.0 & \textbf{81.3} \\
Tolokers & 79.7 & 80.9 & \textbf{81.5} & 78.8 & 81.6 & \textbf{82.4} & 78.6 & 78.8 & \textbf{79.3} \\
Amazon-ratings & 44.4 & \textbf{50.7} & 48.8 & 44.0 & \textbf{51.3} & 50.6 & 44.4 & \textbf{46.7} & 45.4 \\
Questions & 97.0 & \textbf{97.1} & \textbf{97.1} & 97.0 & \textbf{97.3} & \textbf{97.3} & \textbf{97.0} & \textbf{97.0} & \textbf{97.0} \\
Squirrel & 43.7 & 45.4 & \textbf{46.2} & 42.0 & \textbf{48.3} & 48.2 & 43.2 & \textbf{45.9} & 45.5 \\
Roman-Empire & 65.5 & 71.1 & \textbf{75.3} & 65.7 & 72.0 & \textbf{75.7} & 47.7 & 59.4 & \textbf{61.2} \\
\midrule
Mean & 70.2 & 72.7 & \textbf{72.9} & 70.9 & 74.4 & \textbf{75.3} & 68.2 & \textbf{70.5} & 70.4 \\
\bottomrule
\end{tabular}

%% file: tables/prior_proximity.tex
\begin{tabular}{@{}lccc@{}}
\toprule
 & NodePFN's prior & GraphPFN's prior & \ours{} prior \\
\midrule
\multicolumn{4}{@{}l}{\textit{Two statistics of Figure~\ref{fig:plane}}} \\
Distribution gap: SWD$_2$ ($\downarrow$) & 0.269\,{\scriptsize$\pm$0.008} & 0.307\,{\scriptsize$\pm$0.009} & \textbf{0.136\,{\scriptsize$\pm$0.004}} \\
Nearest synthetic graph, homophilous ($\downarrow$) & 0.151\,{\scriptsize$\pm$0.037} & 0.188\,{\scriptsize$\pm$0.072} & \textbf{0.040\,{\scriptsize$\pm$0.006}} \\
Nearest synthetic graph, heterophilous ($\downarrow$) & 0.085\,{\scriptsize$\pm$0.003} & 0.054\,{\scriptsize$\pm$0.005} & \textbf{0.033\,{\scriptsize$\pm$0.005}} \\
Coverage: benchmarks covered ($\uparrow$) & 10.4\,{\scriptsize$\pm$0.8} & 12.0\,{\scriptsize$\pm$1.4} & \textbf{19.2\,{\scriptsize$\pm$1.2}} \\
\midrule
\multicolumn{4}{@{}l}{\textit{Six graph statistics (standardised)}} \\
Distribution gap: SWD$_2$ ($\downarrow$) & 1.22\,{\scriptsize$\pm$0.02} & 0.79\,{\scriptsize$\pm$0.02} & \textbf{0.47\,{\scriptsize$\pm$0.05}} \\
Nearest synthetic graph, homophilous ($\downarrow$) & 1.98\,{\scriptsize$\pm$0.26} & 1.60\,{\scriptsize$\pm$0.11} & \textbf{1.17\,{\scriptsize$\pm$0.06}} \\
Nearest synthetic graph, heterophilous ($\downarrow$) & 1.26\,{\scriptsize$\pm$0.06} & \textbf{0.90\,{\scriptsize$\pm$0.06}} & 0.95\,{\scriptsize$\pm$0.06} \\
Coverage: benchmarks covered ($\uparrow$) & 7.8\,{\scriptsize$\pm$1.9} & 14.4\,{\scriptsize$\pm$1.0} & \textbf{18.8\,{\scriptsize$\pm$3.3}} \\
\bottomrule
\end{tabular}